\pdfoutput=1
\documentclass{article}

\title{Critical Batch Size for LLM Policy Optimization}

\usepackage[hidelinks]{hyperref}

\makeatletter
\newcommand\blfootnote[1]{%
  \begingroup
  \renewcommand\thefootnote{}%
  \footnotetext{#1}%
  \endgroup
}
\makeatother

\author{%
  Rachit Bansal$^{*}$ \qquad
  Clara Mohri$^{*}$ \qquad
  Natalie Abreu \\
  David Alvarez-Melis$^{\dagger}$ \qquad
  Sham Kakade$^{\dagger}$ \\[4pt]
  Kempner Institute at Harvard University
}
\date{}

\usepackage[utf8]{inputenc}
\usepackage{url}
\usepackage{booktabs}
\usepackage{nicefrac}
\usepackage{microtype}
\usepackage{array}
\usepackage{graphicx}
\usepackage{subcaption}
\usepackage{caption}
\usepackage{wrapfig}
\usepackage{amsmath}
\usepackage{amssymb}
\usepackage{amsthm}
\usepackage{bm,bbm}
\usepackage[dvipsnames]{xcolor}
\usepackage{enumitem}
\setlist[itemize,1]{leftmargin=1em,itemsep=0.1em,topsep=0.3em}

\usepackage[left=1in,bottom=1in,top=1in,right=1in]{geometry}
\usepackage{titlesec}
\titlespacing*{\paragraph}{0pt}{1ex plus .5ex}{0.5ex}
\titleformat{\paragraph}[runin]
  {\normalfont\normalsize\bfseries}
  {\theparagraph}{1em}{}[~~]


\usepackage[bottom,flushmargin]{footmisc}
\usepackage{natbib}

\definecolor{RoyalBlue}{RGB}{0,100,170}
\definecolor{peach}{rgb}{1, 0.56, 0.56}
\definecolor{midgray}{RGB}{150,150,150}
\definecolor{EasternBlue}{RGB}{37,150,190}
\definecolor{sand}{RGB}{250,150,120}
\definecolor{grass}{RGB}{120, 190, 50}
\definecolor{sky}{RGB}{50,150,250}
\definecolor{Orange}{RGB}{250,150,50}
\definecolor{Cerulean}{RGB}{80,150,220}
\definecolor{Emerald}{RGB}{62,156,94}
\definecolor{Rouge}{RGB}{250,95,95}
\definecolor{coral}{RGB}{240,128,128}

\definecolor{ColorDef}{RGB}{80, 180, 150}
\definecolor{RevisionRed}{RGB}{240,35,35}
\definecolor{RevisionBlue}{RGB}{80,180,250}
\definecolor{TODO}{RGB}{255,150,50}

\definecolor{shamcolor}{HTML}{1f77b4}   %
\definecolor{davidcolor}{HTML}{ffde21}  %
\definecolor{depencolor}{HTML}{2ca02c}     %
\definecolor{bingbincolor}{HTML}{f26b83}   %
\definecolor{rachitcolor}{HTML}{b027d6}  %

\newcommand{\rachit}[1]{}\newcommand{\cm}[1]{}\newcommand{\na}[1]{}\newcommand{\dam}[1]{}

\makeatletter
\@ifundefined{theorem}{}{}
\makeatother

\def\arxivversion{}   %
\usepackage{amssymb}
\usepackage{amsmath}
\usepackage{latexsym}
\usepackage{graphicx}
\usepackage{color}
\usepackage{graphics}
\usepackage{natbib}
\usepackage{bbm}
\usepackage{cancel}
\usepackage{setspace}
\usepackage{makeidx}
\usepackage[mathscr]{euscript}
\usepackage{mathtools}
\usepackage{array}

\newtheorem{corollary}{Corollary}

\DeclarePairedDelimiter{\bracket}{[}{]}

\DeclareMathOperator*{\E}{\mathbb{E}}

\DeclareMathOperator{\Cov}{Cov}

\DeclareMathOperator{\tr}{\text{tr}}
\DeclareMathOperator{\Nnoise}{\mathcal{N}_{\text{noise}}}
\DeclareMathOperator{\Bcrit}{\mathcal{B}_{\text{crit}}}
\DeclareMathOperator{\Ncrit}{\mathcal{N}_{\text{crit}}}
\DeclareMathOperator{\Kcrit}{\mathcal{K}_{\mathrm{crit}}}

\usepackage{thm-restate}

\newcommand{\cQ}{\mathcal{Q}}

\newcommand{\ignore}[1]{}

\newenvironment{proof*}{\trivlist\item[\hskip\labelsep{\it Proof}{.}]}

\usepackage{tcolorbox}
\definecolor{cornflowerblue}{rgb}{0.39, 0.58, 0.93}
\NewDocumentCommand{\takeaways}{o m}{%
  \begin{tcolorbox}[
    colback=cornflowerblue!10,
    colframe=cornflowerblue!90,
    boxrule=0.5pt,
    arc=0mm,
    left=5pt, right=5pt, top=2pt, bottom=2pt,
    fontupper={\fontsize{9.5pt}{11.75pt}\selectfont}
  ]
    \IfNoValueTF{#1}{\textbf{Takeaways:}}{\textbf{Takeaways on #1:}} #2%
  \end{tcolorbox}%
  \vspace*{-0.1cm}%
}
\NewDocumentCommand{\arxivtakeaways}{o +m}{%
  \ifdefined\arxivversion\IfNoValueTF{#1}{\takeaways{#2}}{\takeaways[#1]{#2}}\fi
}

\usepackage{tikz}
\definecolor{figblue}{HTML}{2B6CB0}
\definecolor{figorange}{HTML}{E07A2F}
\definecolor{figpurple}{HTML}{7C4DBD}
\definecolor{figteal}{HTML}{1B9E77}
\definecolor{figcrimson}{HTML}{C2185B}
\definecolor{figgrey}{HTML}{9A9A9A}
\definecolor{figgreen}{HTML}{2ca02c}    %
\definecolor{figmagenta}{HTML}{c2378f}  %

\hypersetup{
  breaklinks   = true,
  colorlinks   = true,
  urlcolor     = blue,
  linkcolor    = blue,
  citecolor    = blue
}
\begin{document}
\addtocontents{toc}{\protect\setcounter{tocdepth}{-1}}

\maketitle
\blfootnote{$^*$ Equal contribution. $^{\dagger}$ Equal advising.\\ Correspondence to \texttt{\{rachitbansal, cmohri\}@g.harvard.edu}.
}

\begin{abstract}
\noindent Policy optimization has become the dominant post-training technique for large language models, but it is computationally expensive. 
In pretraining, the critical batch size (CBS) characterizes the limit of efficient batch scaling: below this scale, increasing the batch size yields approximately proportional reductions in the training steps needed to reach a target performance.
However, CBS remains poorly understood in LLM policy optimization, where batch size depends on both the number of prompts and the number of generations per prompt, and the objective changes with the policy.
We provide theoretical and empirical insights into the CBS for LLM policy optimization, specifically for on-policy GRPO. 
Our theoretical framework decomposes gradient noise into between-prompt and within-prompt components, suggesting that increasing the number of prompts reduces both sources of noise, whereas increasing the number of generations per prompt reduces only the latter.
Empirically, we find that, as in pretraining, the number of training steps needed to reach a target performance scales approximately inversely with batch size below the CBS. Scaling prompts sustains this relationship to substantially larger batch sizes than scaling generations per prompt.  We further characterize learning-rate scaling, how CBS evolves over training, the effects of advantage estimation noise and KL regularization.

\end{abstract}

\section{Introduction}

As more compute is devoted to policy optimization for large language model (LLM) post-training~\citep{deepseekai2025deepseekv32pushingfrontieropen, wang2026nemotroncascadescalingcascadedreinforcement, arXiv2510.13786}, a central question is how to use additional parallel compute to accelerate training without sacrificing compute efficiency or downstream performance. Increasing the batch size allows more data to be processed in parallel at each optimization step. In the ideal regime, doubling the batch size halves the number of steps required to reach a target performance, leaving the total amount of training data processed unchanged. With sufficient parallel resources, this can reduce training time without increasing total compute. However, beyond a certain scale, increasing the batch size yields diminishing reductions in the required number of steps, increasing the total data and compute needed to reach the target. The \emph{critical batch size} (CBS)~\citep{mccandlish2018empirical, shallue2019measuring, jain2018parallelizing} characterizes this transition: it marks the limit of approximately inverse scaling between batch size and the number of optimization steps needed to reach a target performance.

\begin{figure}[t]
    \centering
    \begin{subfigure}[t]{0.55\linewidth}
        \centering
        \includegraphics[width=\linewidth]{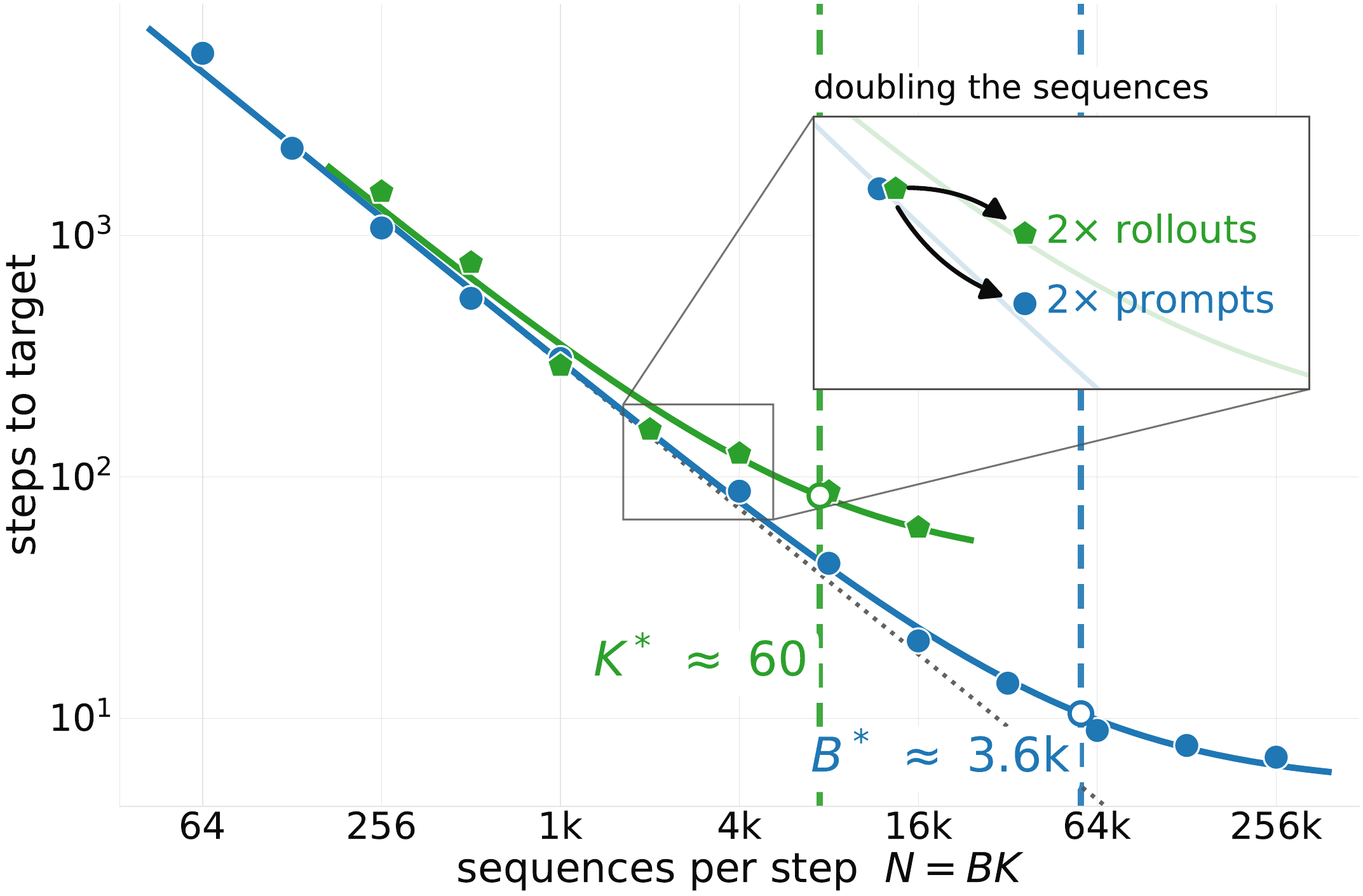}
        \caption{Steps to target.}
        \label{fig:main-steps}
    \end{subfigure}\hfill
    \begin{subfigure}[t]{0.44\linewidth}
        \centering
        \includegraphics[width=\linewidth]{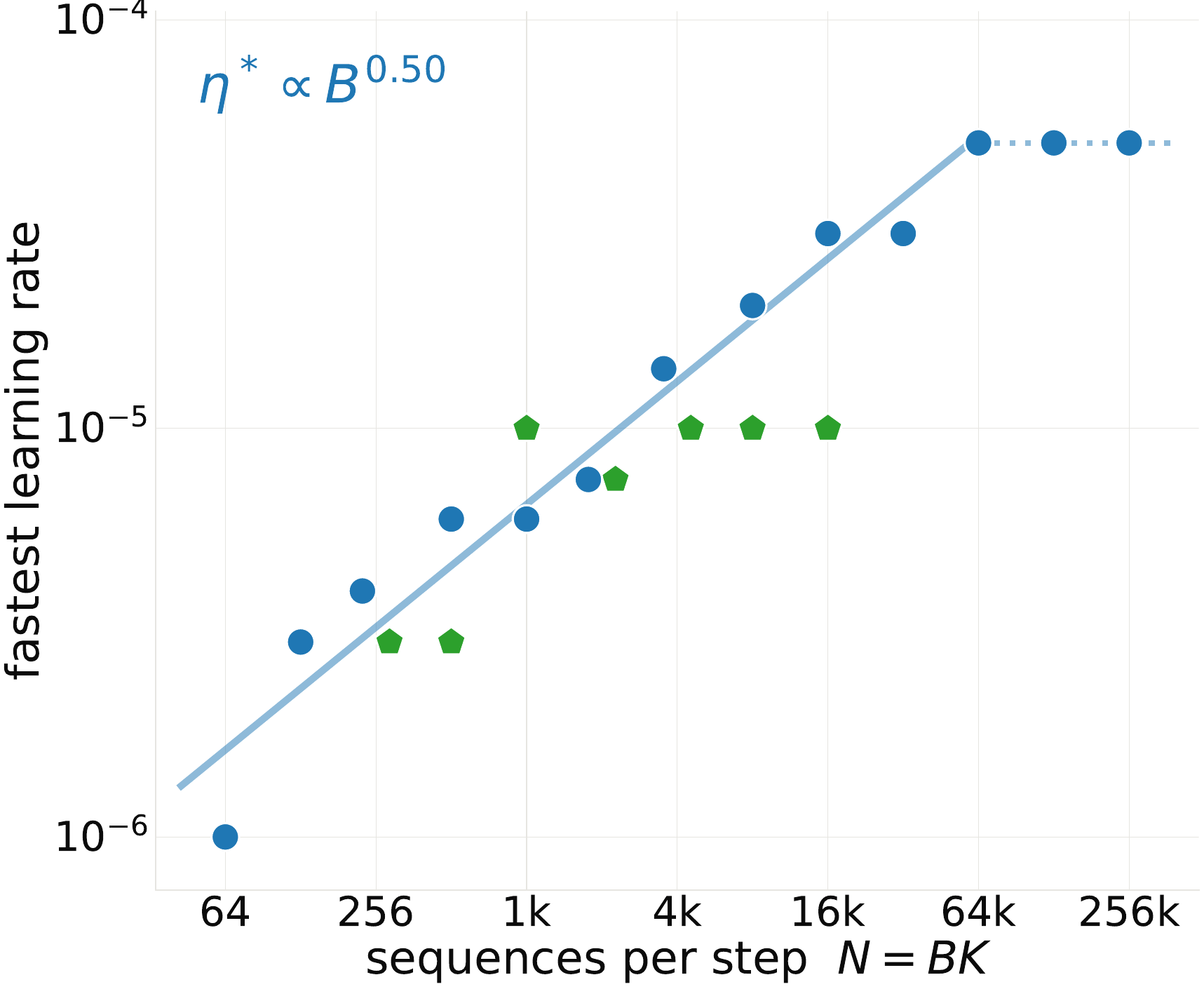}
        \caption{Fastest step size.}
        \label{fig:main-lr}
    \end{subfigure}\\[2pt]
    \caption{\textbf{Critical Batch Size (CBS) measurements for GRPO.}
    Results on Qwen2.5-Math-1.5B-Instruct~\citep{yang2024qwen2} on the DAPO~\citep{yu2025dapo} training set, evaluated on AIME 1983--2024~\citep{aime_1983_2024}.
    (\textbf{\subref{fig:main-steps}})~Steps to 50\% \texttt{mean@1} accuracy. 
    The fitted CBS is $B^* \approx 3.6$k prompts ($N^* \approx 58$k sequences) along the prompts and
    $K^* \approx 60$ rollouts ($N^* \approx 7.7$k sequences) along the rollouts. From $B = 128$, $K = 16$ (157 steps), doubling the prompts decreases the steps to target to $87$, whereas doubling the rollouts only decreases them to 125.
    (\textbf{\subref{fig:main-lr}})~The fastest learning rate grows as about $\sqrt B$ with the
    prompts up to a plateau, whereas along the rollouts it is near-constant.}
    \label{fig:main}
\end{figure}

In this work, we study the CBS for LLM policy optimization, focusing on on-policy GRPO~\citep{shao2024deepseekmath}. While CBS has been studied extensively for supervised learning and pretraining~\citep{hilton2023scaling, zhang2025doescriticalbatchsize, merrill2026critical}, analyzing the CBS for policy optimization poses distinct challenges. In particular, batch size can be increased in two ways: sampling more prompts or generating more responses per prompt. These two scaling strategies need not yield the same reduction in gradient noise and thus may lead to different CBS behavior. We therefore ask: \emph{how far can policy optimization be parallelized along each batch size dimension before returns diminish?}

We begin by developing a noise-scale model of the CBS for GRPO-style algorithms.
We build on the framework of~\cite{mccandlish2018empirical}
to decompose gradient noise into variance
between prompts and variance within prompts.
We derive expressions for the local CBS along both of these batch-size axes.
Under this model, increasing the number of prompts at a fixed number of generations per prompt reduces both sources of variance, whereas increasing generations per prompt reduces only within-prompt variance. Starting from the same batch configuration, doubling the number of prompts admits an optimal step size at least as large as doubling generations per prompt. These results suggest that increasing the number of prompts can offer greater benefits for batch scaling.

Next, we empirically measure CBS for GRPO under several controlled settings. We train Qwen2.5-Math-1.5B-Instruct~\citep{yang2024qwen2} on DAPO~\citep{yu2025dapo} and evaluate on the AIME 1983--2024~\citep{aime_1983_2024} dataset.
We vary the number of prompts and generations per prompt independently, sweeping the learning rate at each batch configuration to identify the run that reaches the target performance in the fewest steps.
In total, we run over 250
GRPO training configurations
using about $26$K GPU hours.
We find that GRPO is highly parallelizable:
inverse scaling between the batch size and the number of training steps up to $64$k sequences per step.
To our knowledge, this is considerably larger
than batch sizes commonly used to post-train
LLMs~\citep{yu2025dapo, mistralai2025magistral, wang2026nemotroncascadescalingcascadedreinforcement}.
Our results also shed light
on effective batch scaling axes
for GRPO,
learning rate scaling, KL regularization,
and advantage estimation.

Overall, our contributions are as follows:

\begin{itemize}[itemsep=3pt, topsep=1pt, parsep=0pt, partopsep=0pt]
    \item[(i)] \textbf{A noise-scale CBS model for on-policy GRPO (\S\ref{sec:theory}).}
    We derive expressions for the local CBS along the prompt and rollout dimensions based on between-prompt and within-prompt gradient noise.

    \item[(ii)] \textbf{Measuring CBS for prompts and rollouts (\S\ref{subsec:scale-prompts-rollouts}).}
    We empirically observe that scaling prompts is a
    more effective batch scaling dimension than scaling rollouts.
    Scaling prompts under fixed number of rollouts yields approximately inverse scaling in optimizer steps up until the CBS is reached (Figure~\ref{fig:main}).

    \item[(iii)] \textbf{Learning rate scaling along each axis (\S\ref{subsec:scale-lr}).}
    We carefully sweep learning rate  choices for all batch scaling settings.
    We observe that the best-performing learning rate grows with the square root of the number of prompts up to the CBS,
    but remains nearly constant as rollouts are scaled up (Figure~\ref{fig:lr-scaling}).

    \item[(iv)]\textbf{CBS grows as a function of target accuracy (\S\ref{subsec:target-choice}). }For a fixed number of rollouts, we compute the CBS when scaling prompts for target accuracies between 35\% and 62\%. We find that the fitted critical batch size $B^*$ grows from about 2K to 8K prompts.
    
    \item[(v)] \textbf{Further characterization of CBS dynamics in GRPO (\S\ref{sec:insights}).}
    We observe that less noisy advantage estimates minimally affect steps-to-target, and hence the CBS (\S\ref{subsec:upsampling}).
    We find that stronger KL regularization  does not strongly affect the CBS.
    
\end{itemize}

 \section{Background}

We begin our study of critical batch size for GRPO by providing background on GRPO (\S\ref{sec:bg-grpo}) and the McCandlish noise-scale model of critical batch size (\S\ref{sec:bg-cbs}) 

\subsection{Group Relative Policy Optimization}
\label{sec:bg-grpo}
GRPO~\citep{shao2024deepseekmath} alternates between sampling and policy updates. Each iteration draws $B$ prompts $\{q_i\}_{i=1}^B$ from the training set, and samples $K$ responses $\{o_{i,k}\}_{k=1}^K$ per prompt from the current policy. Typically in GRPO, there is a correct final answer, such as solving a math problem correctly. Each response is scored by a verifier reward $r_{i,k} \in \{0, 1\}$, where $0$ signifies incorrect and $1$ signifies correct. One of the key innovations of GRPO is to use a \emph{group-relative} advantage,
\begin{equation}
A_{i,k} \;=\; \frac{r_{i,k} - \mu(q_i)}{\sigma(q_i)},
\label{eq:advantage}
\end{equation}
where $\mu(q_i)$ is the average reward of responses to prompt $q_i$, and $\sigma(q_i)$ is the standard deviation.

\subsection{Critical batch size}
\label{sec:bg-cbs}

The critical batch size (CBS) characterizes the limit of
efficient batch scaling: below this scale, doubling batch size
roughly halves the steps needed to reach a target performance,
with little change in total samples processed%
~\citep{mccandlish2018empirical, shallue2019measuring,
jain2018parallelizing, zhang2025doescriticalbatchsize}.

\paragraph{Local noise scale.}
We build on the noise-scale model of
\citet{mccandlish2018empirical}.
Averaging $n$ independent sample gradients reduces their
covariance from $\Sigma$ to $\Sigma/n$, permitting larger
steps until curvature limits further gains.
For a loss with gradient $G$ and Hessian $H$, the crossover
is characterized by
\[
    \Nnoise=\frac{\tr(H\Sigma)}{G^\top HG}.
\]
Under a local quadratic approximation with $H\succeq0$
and $G^\top HG>0$, optimally chosen step sizes yield
expected progress approximately proportional to $n$ when
$n\ll\Nnoise$, and approaching the noiseless limit when
$n\gg\Nnoise$.
This noise scale depends on the current parameters.

\paragraph{Steps to target.}
The local model motivates the empirical relationship
\begin{equation}
    S(n)=S_{\min}\left(1+\frac{\Ncrit}{n}\right),
    \label{eq:mccandlish}
\end{equation}
where we fit both the limiting step count $S_{\min}$
and the effective CBS $\Ncrit$ for a chosen target.
For $n\ll\Ncrit$, steps decrease approximately as $1/n$;
for $n\gg\Ncrit$, they approach $S_{\min}$, so larger
batches primarily increase total samples processed.
The fitted $\Ncrit$ summarizes the full trajectory to
the target and need not equal the local noise scale at
any individual checkpoint.
At $n=\Ncrit$, the fit predicts twice the minimum number of steps, $2S_{\min}$, and twice the minimum number of samples, $2S_{\min}\Ncrit$; we report $\Ncrit$ as the critical batch size throughout.

\section{A noise-scale model of CBS for GRPO}
\label{sec:theory}

Increasing the batch size can reduce gradient noise either by sampling more prompts or by generating more responses to each prompt. These choices need not provide the same benefit: additional responses improve the estimate for an existing prompt, whereas additional prompts also average over differences between prompts. We formalize this distinction by decomposing the gradient covariance and examining its effect on the optimal step size of a single on-policy update.

\subsection{Setup and gradient-noise decomposition}Let $\mathcal Q$ denote the sampling distribution over prompts,
and let $o=(t_1,\ldots,t_{L(o)})$ denote a rollout.
For a fixed advantage function $A(q,o)$, define the unclipped
population surrogate without KL regularization:
\[
J(\theta) = \E_{q \sim \cQ, o \sim \pi_{\theta_{\text{old}}} (\cdot \mid q)} \bracket*{\frac{1}{L(o)} \sum_{l=1}^{L(o)} \frac{\pi_\theta(t_l \mid q, t_{<l})}{\pi_{\theta_\text{old}}(t_l \mid q, t_{<l})} A(q, o)}.
\]
Let $g(q,o)$ denote the contribution of rollout $o$ for prompt
$q$ to the gradient of $J$, evaluated at $\theta_{\mathrm{old}}$. Let
$G=\E_{q,o}[g(q,o)]=\nabla J(\theta_{\mathrm{old}})$, and let $C$ denote the negative Hessian:
$C=-\nabla^2J(\theta_{\mathrm{old}}).$

We analyze a single update at fixed $\theta_{\mathrm{old}}$
under the following assumptions:
\begin{enumerate}
    \item[(A1)] \textbf{Independent sampling.}
    We sample $B$ prompts independently from $\mathcal Q$
    and, conditional on each prompt $q_b$, sample $K$
    independent rollouts from
    $\pi_{\theta_{\mathrm{old}}}(\cdot\mid q_b)$.
    The prompt--rollout groups are independent.

    \item[(A2)] \textbf{Fixed advantages.}
    The advantage $A(q,o)$ is a fixed function of the
    prompt and rollout, independent of the other samples
    in the batch.

    \item[(A3)] \textbf{Regularity.}
    The policy probabilities in the importance ratios
    are twice differentiable near $\theta_{\mathrm{old}}$,
    differentiation through second order can be interchanged
    with expectation, and $\E[\|g(q,o)\|^2]<\infty$.

    \item[(A4)] \textbf{Local curvature.}
    The negative Hessian
    $C$ satisfies
    $C\succeq0$ and $G^\top CG>0$.
\end{enumerate}
We initially hold the advantage function fixed to isolate the effect of batch composition on gradient noise. We return to advantages estimated from sampled rollouts at the end of the section.
We consider the stochastic gradient-ascent update:
\[
\hat G_{B,K}
=
\frac{1}{BK}
\sum_{b=1}^B\sum_{k=1}^K g(q_b,o_{b,k}),
\qquad
\theta_{\mathrm{new}}
=
\theta_{\mathrm{old}}+\epsilon\hat G_{B,K}.
\]
There are two sources of variance in the batch gradient: the expected gradient differs across prompts, and individual rollouts fluctuate around a prompt's expected gradient. The between-prompt and within-prompt covariance
components are defined as follows:
\[
\Sigma_q
=
\Cov_q\!\left(\E_{o\mid q}[g(q,o)]\right),
\qquad
\Sigma_{o\mid q}
=
\E_q\!\left[\Cov_{o\mid q}(g(q,o))\right].
\]
Combining these, the law of total covariance and independent sampling give that the covariance of the gradient estimate can be written as:
\[
\Cov(\hat G_{B,K})
=
\frac{\Sigma_q}{B}
+
\frac{\Sigma_{o\mid q}}{BK}.
\]
Hence, increasing \(K\) improves the gradient estimate for each sampled prompt, but does not change which prompts are represented in the batch. Increasing \(B\), in contrast, averages over both sources of variance.

The covariance decomposition describes how batch composition affects gradient noise. To relate this noise to optimization progress, we follow \citet{mccandlish2018empirical} and evaluate a gradient update under a local quadratic approximation to the population surrogate.
\[
Q(\delta)
=
J(\theta_{\mathrm{old}})
+
G^\top\delta
-
\frac12\delta^\top C\delta.
\]
Hence, $Q(\delta)$  approximates $J(\theta_{\mathrm{old}} + \delta$). For updates in the direction $\hat G_{B,K}$, we choose step size $\epsilon$, independently of the sampled
batch, to maximize $\E[Q(\epsilon\hat G_{B,K})-Q(0)]$.
This optimization is exact for $Q$; its interpretation as
improvement in $J$ depends on the quadratic approximation. We measure each noise contribution relative to the curvature along the population gradient.
Define the curvature-weighted noise scales
\[
\sigma_{\mathrm{prompt}}^2
=
\frac{\tr(C\Sigma_q)}{G^\top CG},
\qquad
\sigma_{\mathrm{rollout}}^2
=
\frac{\tr(C\Sigma_{o\mid q})}{G^\top CG}.
\]

\subsection{Local batch-scaling results}
We first characterize how the two noise components limit the optimal step size and expected improvement.
\begin{restatable}[Optimal step size of an on-policy update]
{theorem}{OnPolicyCBS}
\label{thm:onpol-bcrit}
Under Assumptions~(A1)--(A4), the scalar step size maximizing $\E[Q(\epsilon\hat G_{B,K})-Q(0)]$ is:
\[
\epsilon_{\mathrm{opt}}(B,K)
=
\frac{\epsilon_{\max}}
{1+\dfrac{\sigma_{\mathrm{prompt}}^2}{B}
  +\dfrac{\sigma_{\mathrm{rollout}}^2}{BK}},
\qquad
\epsilon_{\max}
=
\frac{\|G\|^2}{G^\top CG},
\]
where $\epsilon_{\max}$ is the optimal step size for the noiseless population gradient. The corresponding maximal expected quadratic improvement is
$\frac12\epsilon_{\mathrm{opt}}(B,K)\|G\|^2$.
\end{restatable}
The proof is given in Appendix~\ref{subsec:onpol-brit-proof}. Increasing \(B\) reduces both noise terms, so \(\epsilon_{\mathrm{opt}}(B,K)\to\epsilon_{\max}\) as \(B\to\infty\) for any fixed \(K\). Increasing \(K\) reduces only within-prompt noise. Thus, for fixed \(B\),
\[
\epsilon'_{\max}(B)
:=\lim_{K\to\infty}\epsilon_{\mathrm{opt}}(B,K)
=\frac{\epsilon_{\max}}{1+\sigma_{\mathrm{prompt}}^2/B}
\leq\epsilon_{\max},
\]
with strict inequality when \(\sigma_{\mathrm{prompt}}^2>0\). In the following results, we consider the implications of Theorem~\ref{thm:onpol-bcrit} for the critical prompt size and the critical rollout size.

\begin{corollary}[Critical prompt and rollout counts]
\label{cor:bcrit}
\label{rem:kcrit}
Under the assumptions of Theorem~\ref{thm:onpol-bcrit},
the critical counts along the two batch-size dimensions are
\[
    \Bcrit(K)
    =
    \sigma_{\mathrm{prompt}}^2
    +\frac{\sigma_{\mathrm{rollout}}^2}{K},
    \qquad
    \Kcrit(B)
    =
    \frac{\sigma_{\mathrm{rollout}}^2}
         {B+\sigma_{\mathrm{prompt}}^2}.
\]
Specifically, the optimal step size admits the equivalent forms
\[
    \epsilon_{\mathrm{opt}}(B,K)
    =
    \frac{\epsilon_{\max}}{1+\Bcrit(K)/B}
    =
    \frac{\epsilon'_{\max}(B)}{1+\Kcrit(B)/K}.
\]
\end{corollary}

Both axes have the same functional dependence on batch size,
but generally approach different step-size ceilings.
Moreover, $\Kcrit(B)$ is nonincreasing in $B$: the model
predicts diminishing returns from additional rollouts at
smaller rollout counts when more prompts are sampled. We can also compare the two scaling choices directly at a matched sequence budget.

\begin{corollary}[Doubling prompts versus rollouts]
\label{cor:what-to-double}
Under the assumptions of Theorem~\ref{thm:onpol-bcrit},
consider increasing a batch of $B$ prompts and $K$ rollouts
per prompt to $2BK$ sequences.
Doubling prompts yields an optimal step size at least as
large as doubling rollouts per prompt:
\[
    \epsilon_{\mathrm{opt}}(2B,K)
    \geq
    \epsilon_{\mathrm{opt}}(B,2K),
\]
with strict inequality when $\sigma_{\mathrm{prompt}}^2>0$.
The same ordering holds for maximal expected quadratic
improvement.
\end{corollary}

\begin{proof*}
Both allocations halve the within-prompt noise contribution,
but only doubling prompts halves the between-prompt contribution.
The step-size comparison follows from
Theorem~\ref{thm:onpol-bcrit}.
The improvement comparison follows because maximal expected
quadratic improvement equals
$\frac12\epsilon_{\mathrm{opt}}\|G\|^2$.
\hfill $\square$
\end{proof*}

The fixed-advantage assumption (A2) separates gradient sampling
noise from advantage estimation. In practice, estimating
advantages from a shared group of rollouts introduces dependence
between their gradient contributions. We study this effect using
leave-one-out (RLOO) advantages~\citep{ahmadian2024back},
\[
\hat A_k
=
r(q,o_k)-\frac{1}{K-1}\sum_{j\ne k}r(q,o_j),
\]
which estimate the population-centered advantage
$A(q,o)=r(q,o)-\E_{o\mid q}[r(q,o)]$.
The following result quantifies the additional noise from
estimating this baseline. While these advantage estimates differ from GRPO in that a sample's own reward is not used to estimate the the mean reward and that there is no standard-deviation normalization, studying the RLOO advantage simplifies the dependence analysis.

\begin{restatable}[Critical prompt count with RLOO advantages]
{corollary}{AdvantageEstimation}
\label{cor:advantage}
Assume (A1), (A3), and (A4), with $J$ and the noise scales
defined using the population-centered advantage above. Suppose $K\geq2$, rollout length is fixed conditional on each prompt, and the moments appearing in the proof are finite.
Using RLOO advantages, the critical
prompt count is
\[
    \Bcrit^{\mathrm{RLOO}}(K)
    =
    \sigma_{\mathrm{prompt}}^2
    +
    \frac{\sigma_{\mathrm{rollout}}^2}{K}
    +
    \frac{\sigma_{\mathrm{RLOO}}^2}{K(K-1)},
\]
where $\sigma_{\mathrm{RLOO}}^2\geq0$ is a finite constant,
independent of $B$ and $K$.
\end{restatable}

The proof is deferred to Appendix~\ref{subsec:rloo-proof}. This result implies that the baseline estimation adds a nonnegative correction of order $K^{-2}$ at a fixed policy, preserving the between-prompt term and the $K^{-1}$ within-prompt term.

The results of this section characterize a single update. Relating them to steps required to reach a target accuracy additionally requires a model of how local improvement and the noise scales evolve along training.

\section{Measuring the CBS for GRPO}
\label{sec:experiments}

\begin{figure}[t]
    \centering
    \begin{subfigure}[t]{0.495\linewidth}
        \centering
        \includegraphics[width=\linewidth]{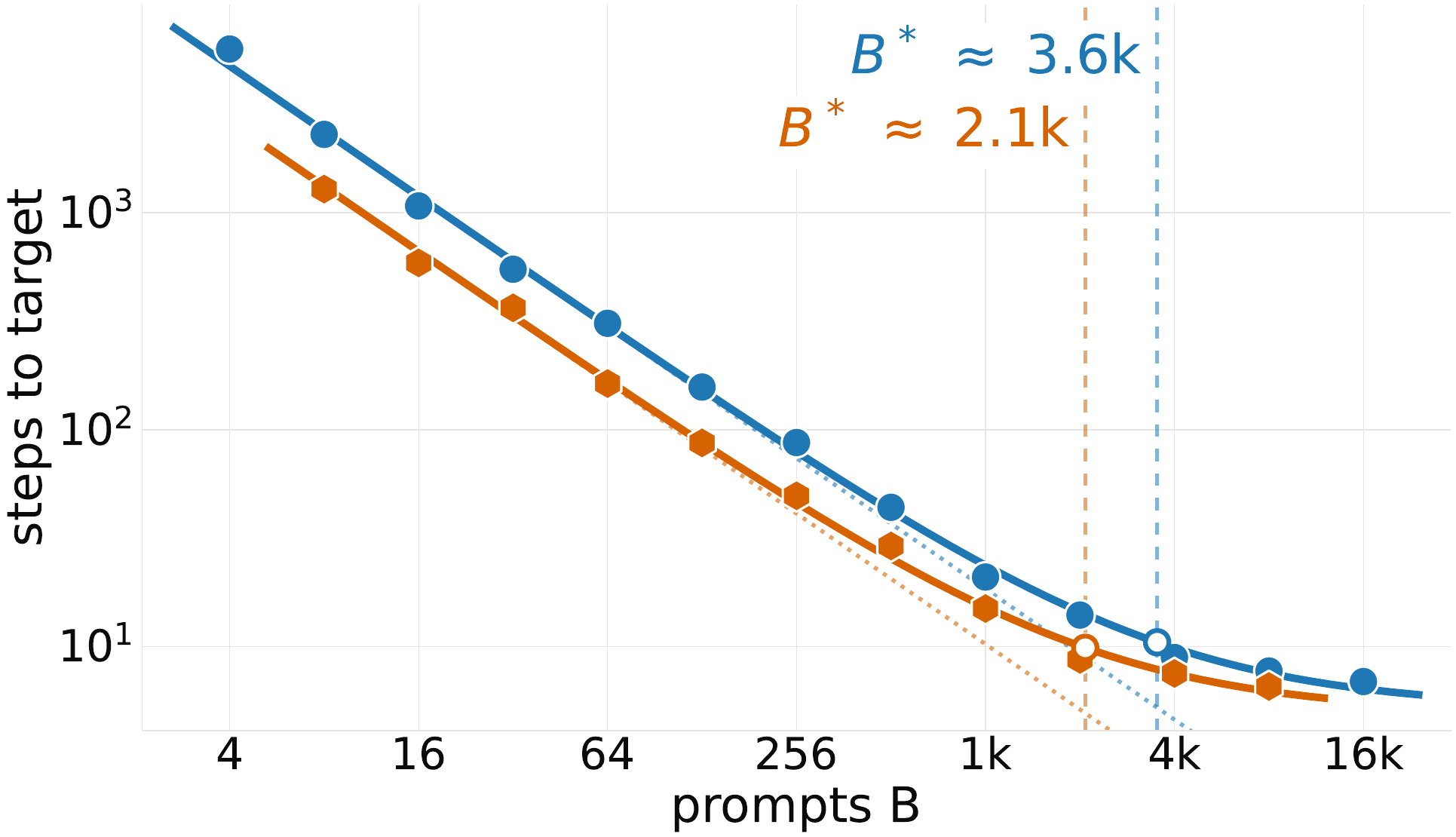}
        \caption{Scaling prompts.}
        \label{fig:sweeps-prompts}
    \end{subfigure}\hfill
    \begin{subfigure}[t]{0.495\linewidth}
        \centering
        \includegraphics[width=\linewidth]{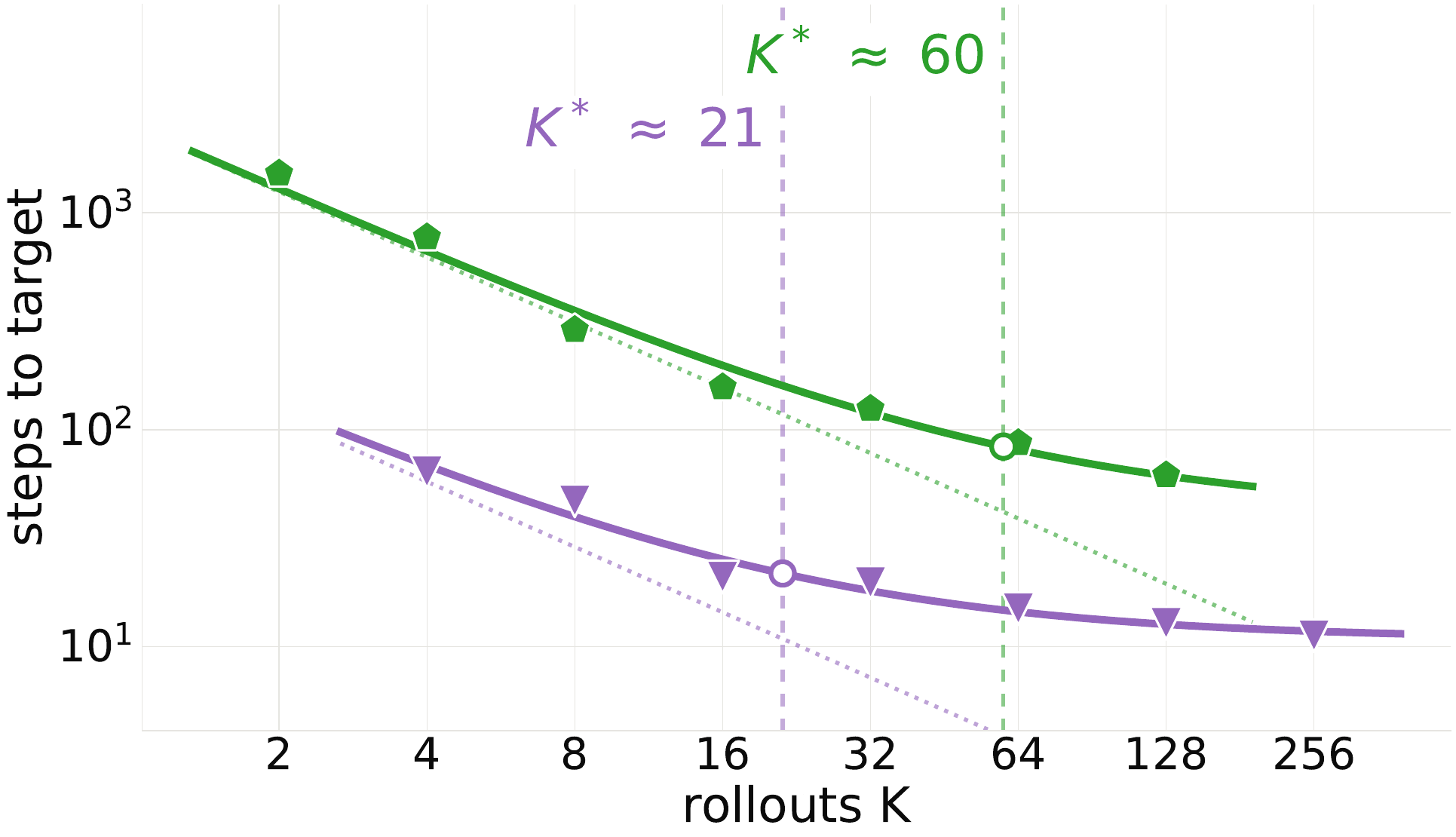}
        \caption{Scaling rollouts.}
        \label{fig:sweeps-rollouts}
    \end{subfigure}\\[2pt]
    \includegraphics[width=\linewidth]{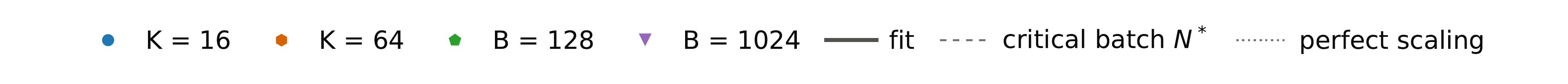}
    \caption{\textbf{Steps to target across batch size scaling axes.}
    (\textbf{\subref{fig:sweeps-prompts}})~Scaling the prompts $B$ at $K = 16$ and $K = 64$ rollouts per prompt; steps initially decrease approximately as \(1/B\).
    (\textbf{\subref{fig:sweeps-rollouts}})~Scaling the rollouts $K$ at $B = 128$ and $B = 1024$ prompts: approximately linear scaling holds at $B=128$, whereas for $B=1024$, we see little evidence of linear scaling.}
    \label{fig:sweeps}
\end{figure}

In this section, we empirically examine the CBS
for LLM policy optimization.
We examine the effects of scaling prompts and rollouts, and step size scaling rules with increasing batch size.

\textbf{Experimental setup.}
We train Qwen2.5-Math-1.5B-Instruct~\citep{yang2024qwen2}
on the DAPO training dataset~\citep{yu2025dapo}
and evaluate the \texttt{mean@1} performance on the AIME-1983--2024 dataset~\citep{aime_1983_2024}
as our target metric.
For all our experiments,
we use on-policy GRPO~\citep{shao2024deepseekmath} as our policy optimization algorithm,
and a maximum response length of $3072$ tokens. 

\textbf{Measurement procedure. }
We measure CBS using the steps-to-target:
the number of  steps needed to reach $\texttt{mean@1} \geq T$, where $T$ is the target accuracy. For this section we focus on 50\% target accuracy, although in the following section we consider higher target accuracies as well. We  fit $S_{\min}$ and $x^*$ to $S(x) = S_{\min}(1 + x^*/x)$, where $x = B$ for prompt sweeps and $x = K$
 for rollout sweeps. We report the fitted $x^*$ as the critical batch size, both in the swept dimension ($B^*$ or $K^*$) and in total sequences per step, $N^* = B^*K$ or $BK^*$. At $N^*$ the fit predicts twice the minimum number of steps; well below it, doubling the batch size nearly halves the steps, and above it the reductions diminish. Training details, hyperparameter grids, and the measurement protocol are provided in Appendix~\ref{app:exp_details}; the validation trajectories for every experiment are provided in Appendix~\ref{app:trajectories}.

\subsection{Batch size scaling}
\label{subsec:scale-prompts-rollouts}
We scale the number of prompts \(B\) at fixed \(K\in\{16,64\}\), and rollouts per prompt \(K\) at fixed \(B\in\{128,1024\}\).

\textbf{Steps to target when scaling prompts. }Figure~\ref{fig:sweeps-prompts} reports the number of steps required to reach the target accuracy as we increase the prompt batch size \(B\), holding generations per prompt fixed at \(K=16\) or \(K=64\). In both sweeps, steps to target initially decrease approximately inversely with \(B\), with diminishing reductions at larger batch sizes. The fitted critical batch sizes are \(B^*\approx 3.6\)K prompts for \(K=16\) and \(B^*\approx 2.1\)K prompts for \(K=64\), corresponding to \(N^*\approx 58\)K and 136K sequences per step, respectively. Comparing these two sweeps, \(K=64\) yields a smaller critical batch size in prompts but a larger one in sequences than \(K=16\). This is consistent with Corollary~\ref{cor:bcrit}, which suggests that $\Bcrit(K)$ decreases with $K$ provided $\sigma^2_{\mathrm{rollout}} > 0$. 

\textbf{Steps to target when scaling rollouts. } 
Figure~\ref{fig:sweeps-rollouts} reports the corresponding sweeps over generations per prompt \(K\), holding the prompt batch size fixed at \(B=128\) or \(B=1024\). Steps to target decrease with \(K\), but the reductions become smaller as \(K\) increases. The fitted critical batch sizes are \(K^*\approx 60\) for \(B=128\) and \(K^*\approx 21\) for \(B=1024\), corresponding to \(N^*\approx 7.7\)K and 22K sequences per step. Thus, the sweep with the larger prompt batch size reaches diminishing returns at fewer generations per prompt.

\textbf{Comparisons at a matched sequence batch size.}
Returns diminish earlier along the rollout axis than along the prompt axis. 
At \(N=16{,}384\) sequences per step, \((B,K)=(1024,16)\) reaches the target in 21 steps, compared with 62 steps for \((128,128)\). At \(N=32{,}768\), the corresponding comparison is 14 steps for \((2048,16)\) versus 20 for \((1024,32)\). Thus, in these comparisons, allocating the same sequence batch size across more prompts reduces the number of steps needed to reach the target.
This finding is qualitatively consistent with Theorem~\ref{thm:onpol-bcrit} and Corollary~\ref{cor:what-to-double}.

\subsection{Learning rate scaling}
\label{subsec:scale-lr}

\begin{figure}[t]
    \centering
    \begin{subfigure}[t]{0.655\linewidth}
        \centering
        \includegraphics[width=\linewidth]{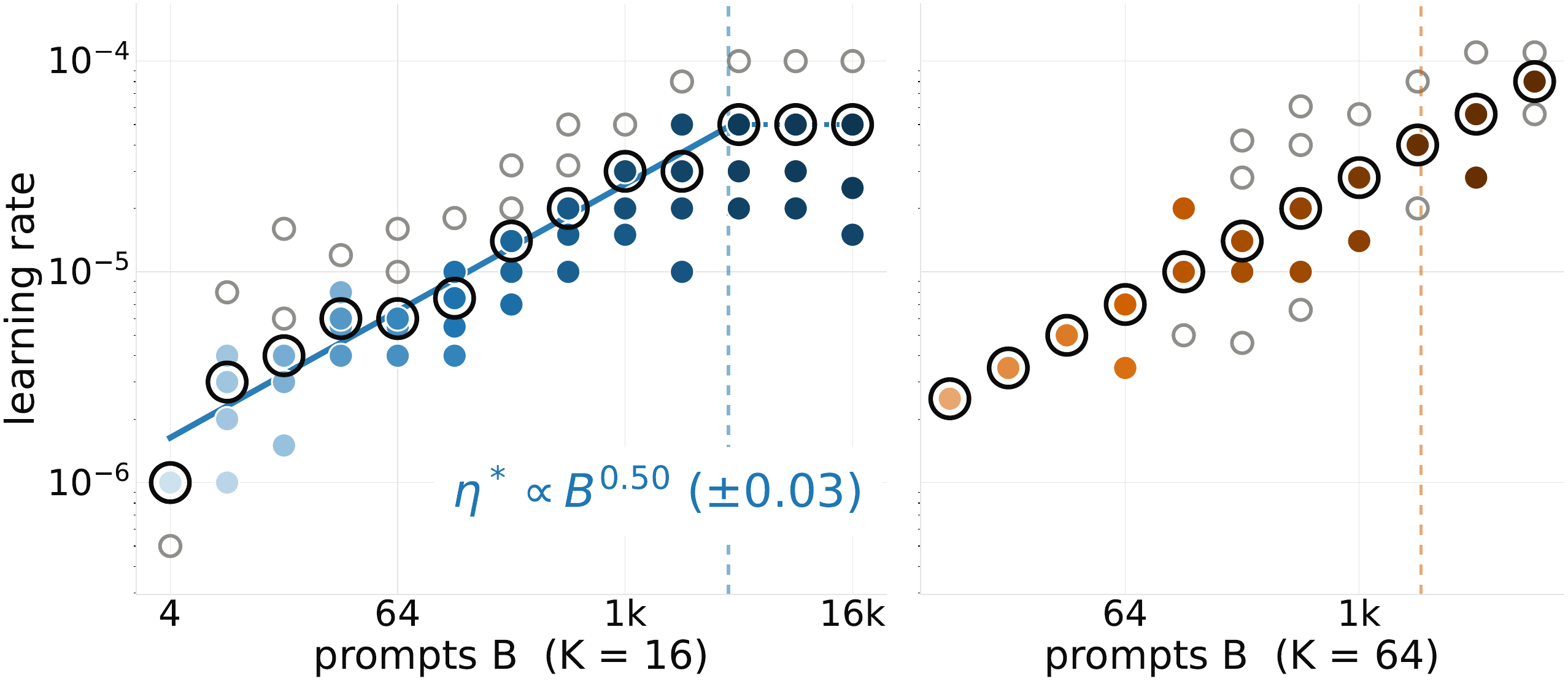}
        \caption{Scaling prompts at fixed $K$.}
        \label{fig:lr-prompt-sweep}
    \end{subfigure}\hfill
    \begin{subfigure}[t]{0.33\linewidth}
        \centering
        \includegraphics[width=\linewidth]{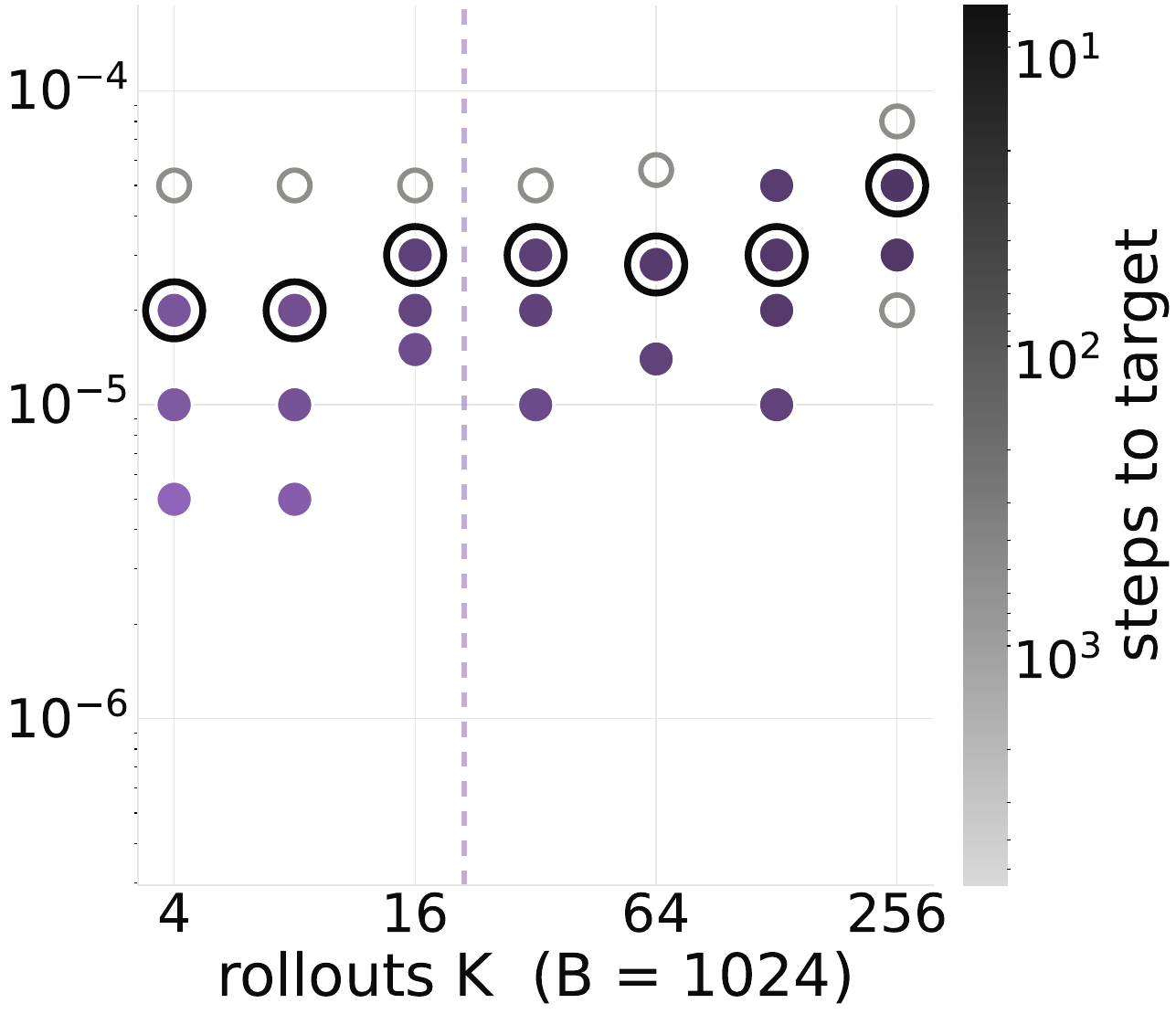}
        \caption{Scaling rollouts at fixed $B$.}
        \label{fig:lr-rollout-sweep}
    \end{subfigure}\\[2pt]
    \includegraphics[width=\linewidth]{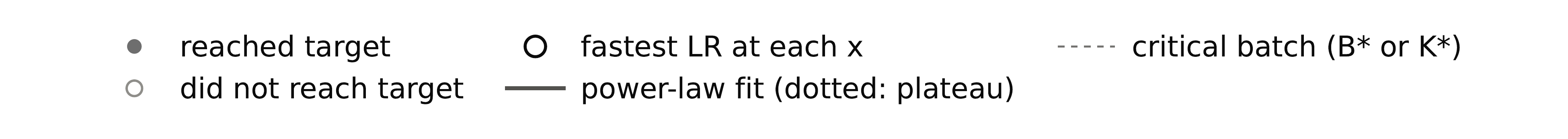}
    \caption{\textbf{Learning rate scaling with batch size.} We report the fastest tested step size for various batch size choices.  Learning rates are determined to be empirically optimal for each configuration by validating that both a higher and lower learning rate do not attain the target accuracy using the same number of steps. (\textbf{\subref{fig:lr-prompt-sweep}}) When scaling prompts at $K=16$, we find that the  optimal learning rate scales about proportionally to $\sqrt B$ up until the critical batch size. (\textbf{\subref{fig:lr-rollout-sweep}}) When scaling rollouts at fixed prompt batch size, we find that the optimal learning rate is near-constant. }

    \label{fig:lr-scaling} 
\end{figure}

For the majority of settings in \S\ref{subsec:scale-prompts-rollouts}, we sweep the learning rate. We consider a learning rate to be optimal when both nearby higher and lower learning rates do not reach the target in fewer steps. We report the sweeps and the resulting scaling of the optimal learning rate in Figure~\ref{fig:lr-scaling}.

\paragraph{Prompts and rollouts follow different learning rate regimes.}
When scaling prompts at $K=16$, the optimal learning rate scales proportionally to the square root of the batch size, and appears to plateau around the region of the critical batch size (Figure~\ref{fig:lr-prompt-sweep}). This observation is consistent with findings of~\citet{meterez2026seesawacceleratingtrainingbalancing} and related to results reported in~\citet{li2024surge}. For $K=64$, we use this rule to guide the choice of learning rate in order to minimize compute spent. At higher batch sizes, we evaluate nearby learning rates as well and confirm that the rule appears to transfer to $K=64$. These findings are consistent with the concurrent work of~\citet{li2026larger}.

In contrast, when scaling rollouts while keeping the prompts fixed, the optimal learning rate is approximately constant. Our findings imply that the optimal learning rate depends largely on the prompt batch size.

\section{Further characterizations of CBS dynamics}
\label{sec:insights}

\begin{figure}[t]
    \centering
    \begin{subfigure}[t]{0.5\linewidth}
        \centering
        \includegraphics[width=\linewidth]{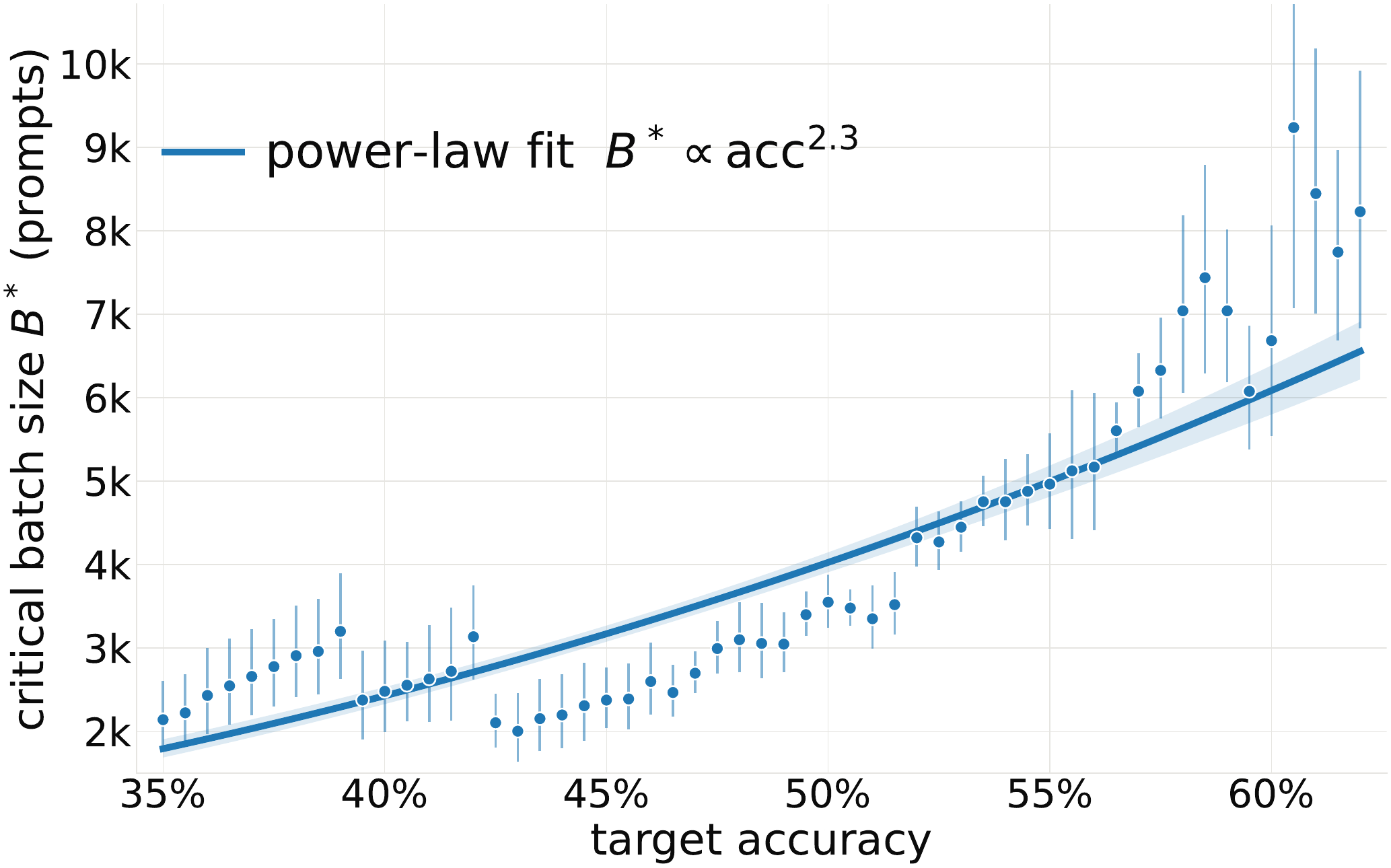}
        \caption{Fitted $\Ncrit$ over training. }
        \label{fig:cbs-vs-tokens}
    \end{subfigure}\hfill
    \begin{subfigure}[t]{0.5\linewidth}
        \centering
        \includegraphics[width=\linewidth]{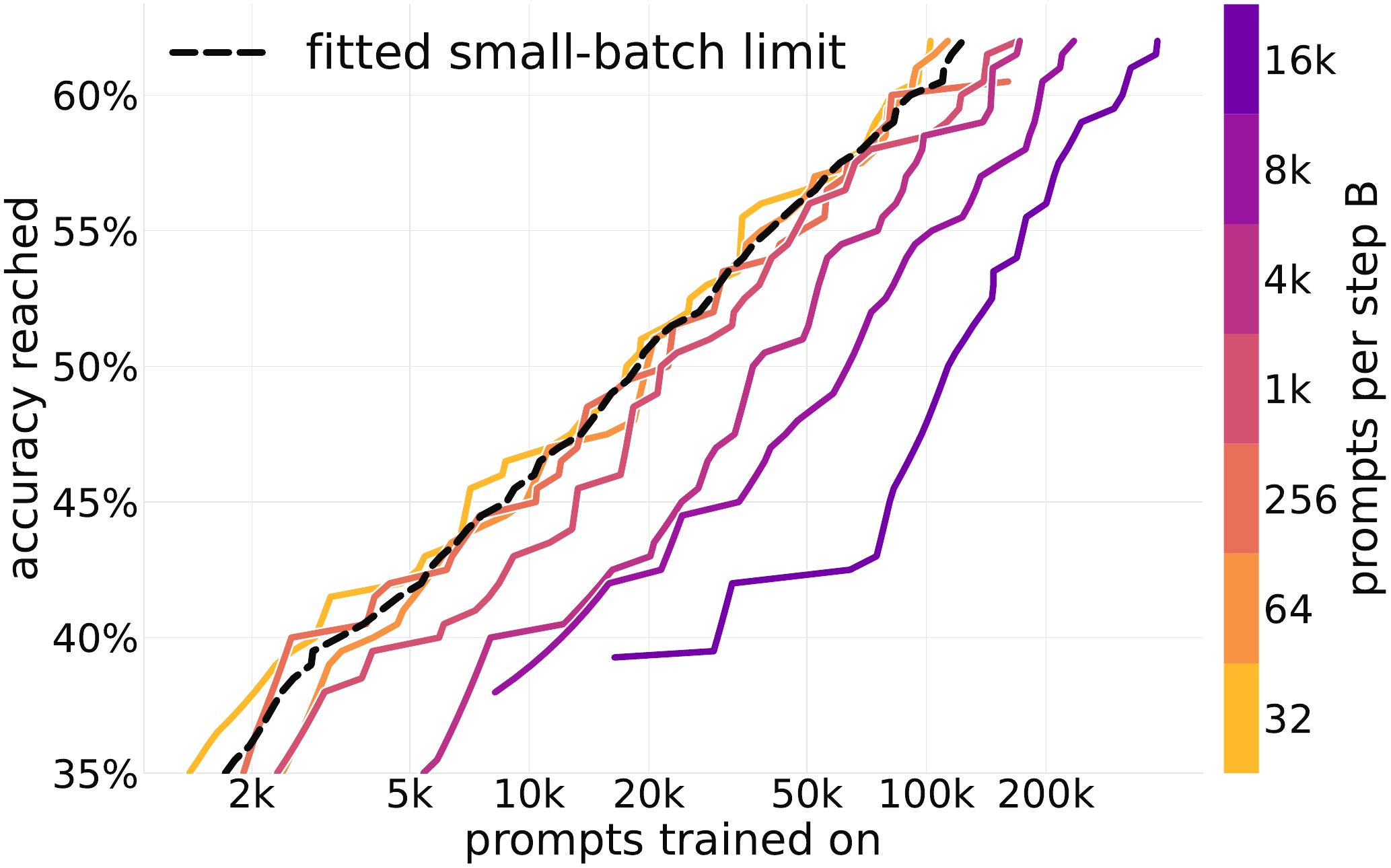}
        \caption{Accuracy at a fixed prompt budget.}
        \label{fig:prompts-vs-maxacc}
    \end{subfigure}

    \caption{
    \textbf{Fitted CBS grows with target accuracy.} 
    (\textbf{\subref{fig:cbs-vs-tokens}}) Fitted $B^*$ at all target accuracies in increments of 0.5 percentage points between 35\% and 62\%. The measured critical prompt size grows from about 2.1K to 8.2K and we fit a power-law with exponent $2.3$.
    (\textbf{\subref{fig:prompts-vs-maxacc}}) Accuracy after training on a fixed number of prompts for each prompt batch size. The fitted small-batch limit is $S_{\min} \times B^*$  for each target accuracy, where $S_{\min}$ and $B^*$ are both fitted.
    \label{fig:further}
    }
\end{figure}
\subsection{CBS Estimates Across Target Accuracies}
\label{subsec:target-choice}

The noise scales $\sigma_{\mathrm{prompt}}^2$ and $\sigma_{\mathrm{rollout}}^2$ in Theorem~\ref{thm:onpol-bcrit} can change as the policy changes, suggesting that the CBS need not remain constant over training. We examine how the estimated CBS depends on the target accuracy for the prompt batch size sweep at $K=16$. We restrict our attention to batch sizes of at least $32$, as these are more amenable in terms of wall-clock time to reach high accuracy.  For each target accuracy $T$ between $35\%$ and $62\%$, we select, at each batch size, the learning rate that reaches $T$ in the fewest steps among those tested. We then fit
\[
S_T(B)=S_{\min,T}\left(1+\frac{B_T^*}{B}\right),
\]
where $S_T(B)$ is the number of steps needed to reach $T$, and $B_T^*$ is the fitted critical batch size. These fits characterize training from initialization to each target.

Figure~\ref{fig:cbs-vs-tokens} reports the fitted critical batch sizes across targets. We find that $B_T^*$ increases from approximately 2.1K at $T=35\%$ to 8.2K at $T=62\%$.  To relate these estimates to the amount of training data required, we compute the small-batch asymptote of total prompt draws needed to reach each target. Under the fitted model,
\[
B S_T(B)=S_{\min,T}(B+B_T^*),
\]
so this asymptote is $D_T=S_{\min,T}B_T^*$. We count prompt draws, including repeated draws of the same prompt and report results in Figure~\ref{fig:prompts-vs-maxacc}. Across the targets studied, both $D_T$ and $B_T^*$ increase.

Overall, higher target accuracies are associated with larger estimated critical batch sizes and greater prompt requirements. This pattern is consistent with CBS increasing over training and resembles findings in pretraining~\citep{zhang2025doescriticalbatchsize, merrill2026critical}, although our measurements do not directly establish how the local CBS evolves along an individual training trajectory.

\subsection{Effect of advantage noise on CBS}
\label{subsec:upsampling}

\begin{figure}[t]
    \centering
    \begin{subfigure}[t]{0.53\linewidth}
        \centering
        \includegraphics[width=\linewidth]{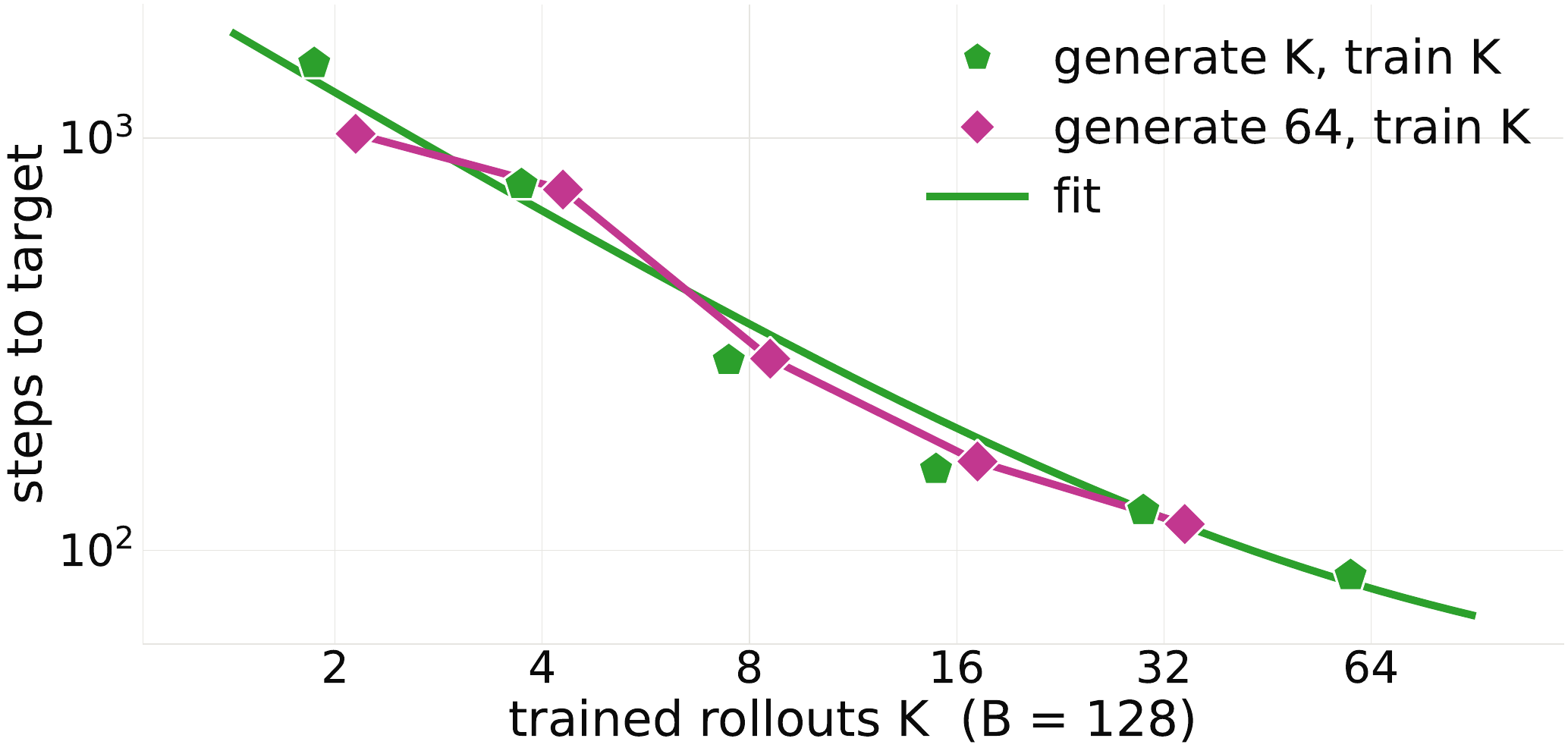}
        \caption{Steps to target.}
        \label{fig:upsampling-steps}
    \end{subfigure}\hfill
    \begin{subfigure}[t]{0.46\linewidth}
        \centering
        \includegraphics[width=\linewidth]{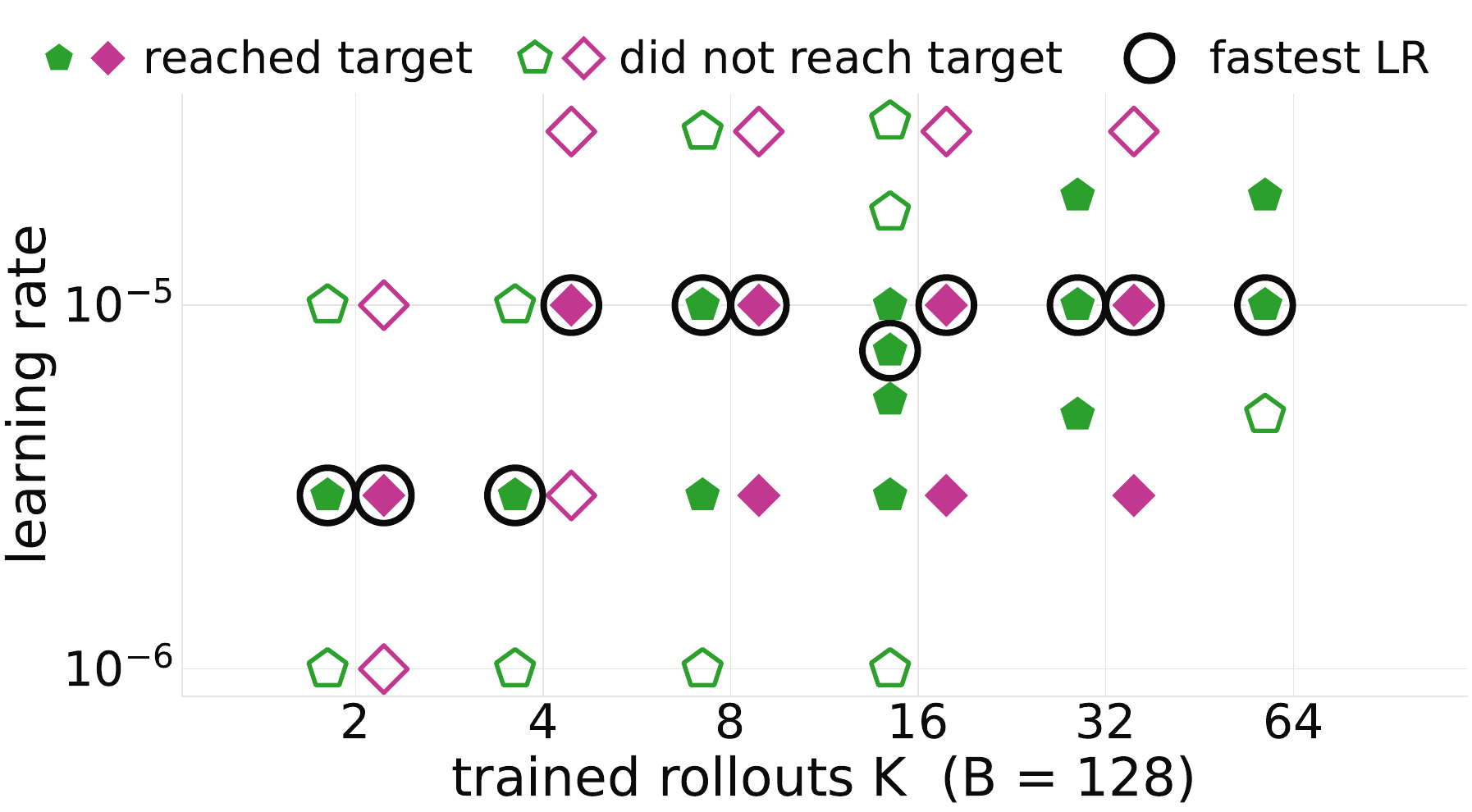}
        \caption{Fastest step size.}
        \label{fig:upsampling-lr}
    \end{subfigure}
    \caption{\textbf{Effect of advantage estimate quality.} (\textbf{\subref{fig:upsampling-steps}})
    We report steps to target accuracy as a function of the sequences trained on per step. Using upsampled advantages does not appear to strongly affect the number of steps required to reach $50\%$ accuracy except for at $K=2$. (\textbf{\subref{fig:upsampling-lr}}) We report the optimal learning rate as a function number of rollouts trained on per prompt. We find that training with upsampled advantages does not particularly change the optimal learning rate.}
    \label{fig:upsampling}
\end{figure}

The number of rollouts per prompt not only affects training batch size, but also the advantage estimation: the advantage is computed as a function of the rewards of rollouts for each prompt. We additionally examine whether the number of rollouts used for \emph{advantage estimation} is an important axis independent of the number of rollouts used for training.

Standard GRPO generates $K$ rollouts, computes group-relative advantages with those $K$ rollouts, and uses the same $K$ rollouts for the gradient update.
In contrast, we consider an \emph{upsampling} setting in which we use $K_{\text{train}}$ rollouts for the optimizer step but $K_{\text{adv}} > K_{\text{train}}$ rollouts for the advantage estimation. We fix $K_\text{adv} = 64$ rollouts for advantage estimation and vary $K_{\text{train}}$, and compare this to the standard GRPO setting with $K_{\text{adv}} = K_{\text{train}}$. Both settings use the same number of sequences in the gradient update, but the upsampling setting generates additional sequences for advantage estimation. 

We report results in Figure~\ref{fig:upsampling}; further details are provided in Appendix~\ref{app:upsampling-impl}.
While upsampling reduces the noise in the advantage estimate, we observe that it minimally departs from the steps-to-target curve of standard GRPO. These findings imply that gradient noise introduced by advantage estimation may not play a central role in determining the CBS.

\subsection{Wall-clock time on fixed hardware}

\begin{figure}[t]
  \centering
  \begin{subfigure}[b]{0.332\linewidth}
    \centering
    \includegraphics[width=\linewidth]{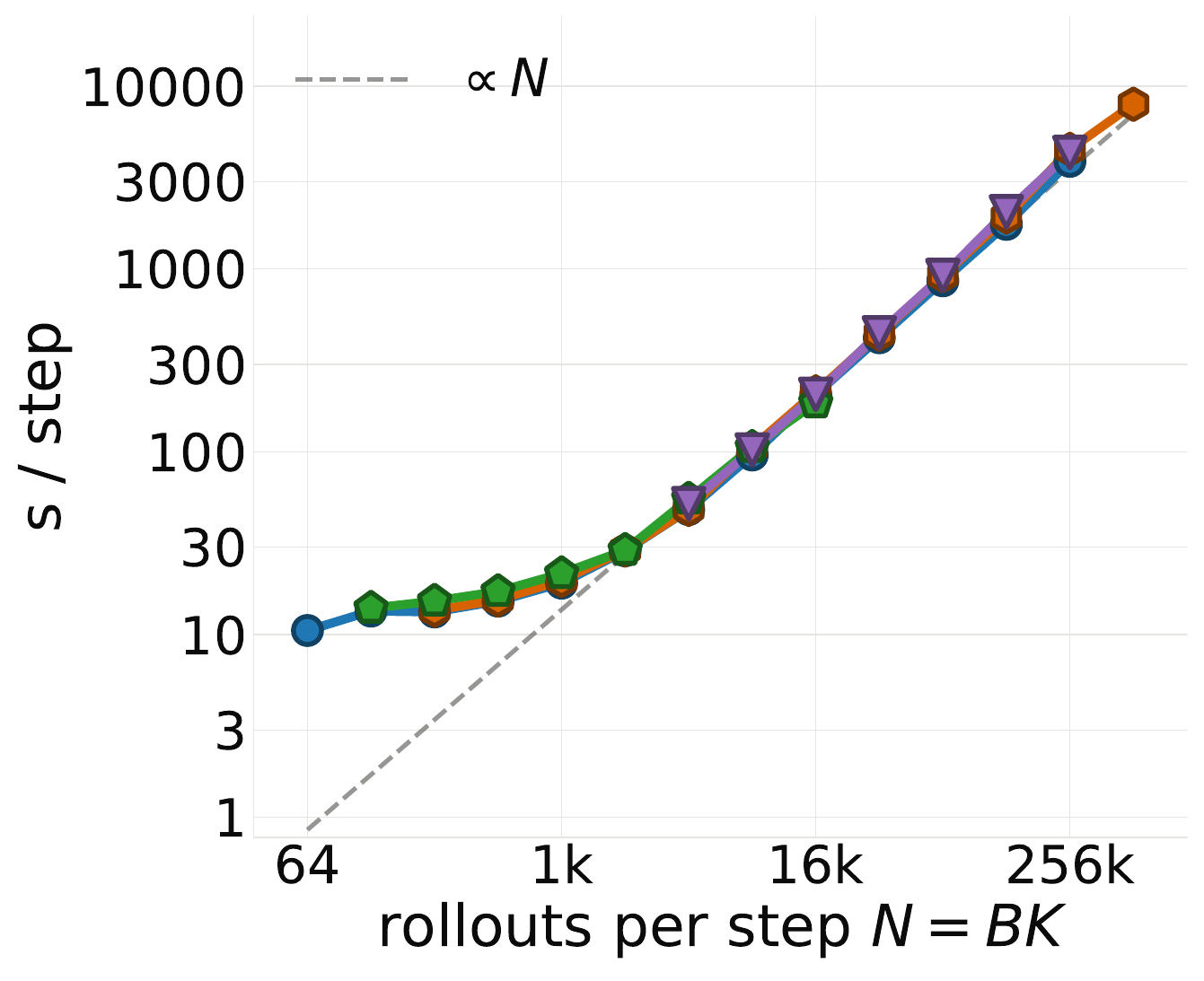}
    \caption{Generation time per step.}
    \label{fig:wallclock-gen}
  \end{subfigure}\hfill
  \begin{subfigure}[b]{0.332\linewidth}
    \centering
    \includegraphics[width=\linewidth]{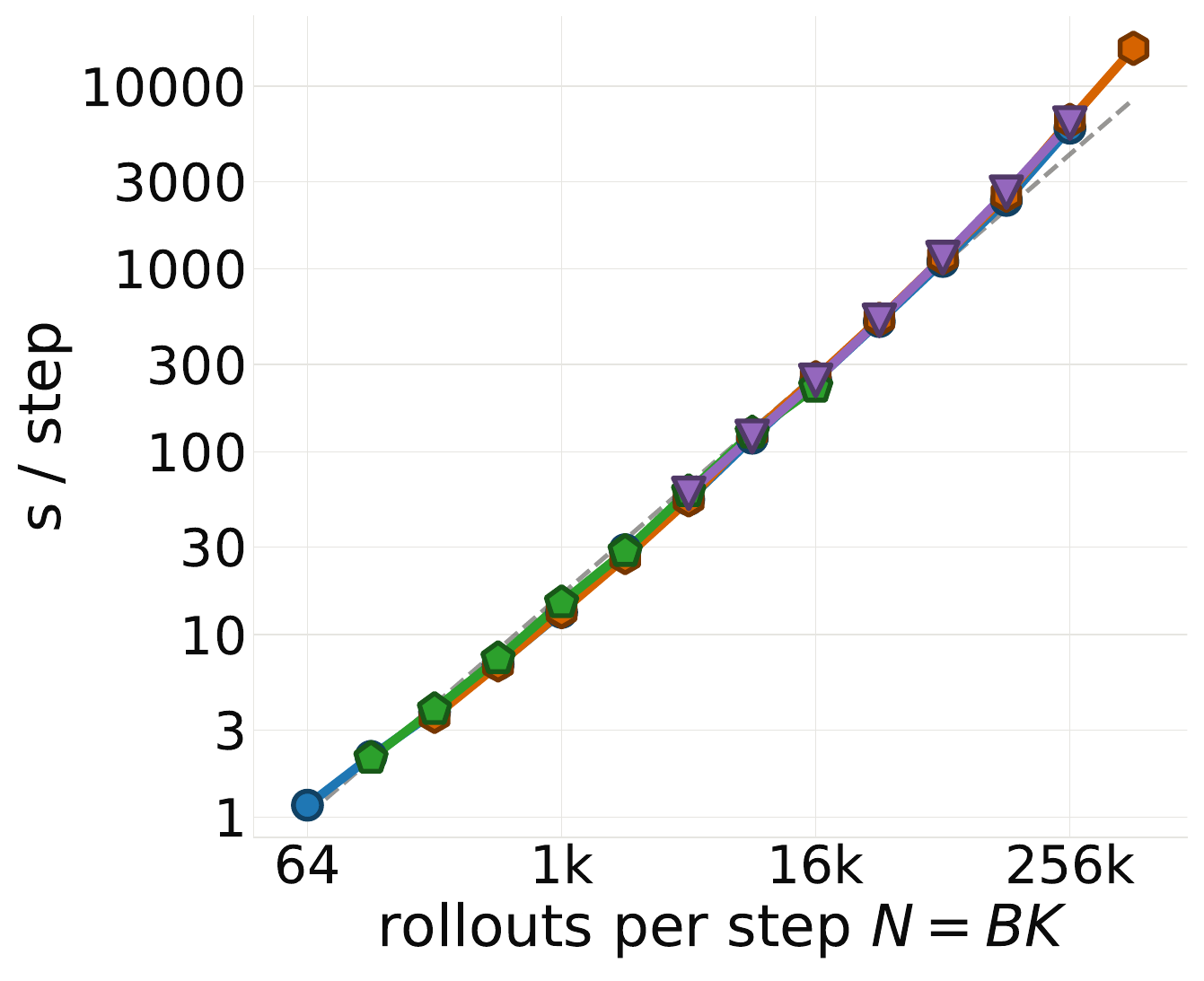}
    \caption{Optimization time per step.}
    \label{fig:wallclock-train}
  \end{subfigure}\hfill
  \begin{subfigure}[b]{0.303\linewidth}
    \centering
    \includegraphics[width=\linewidth]{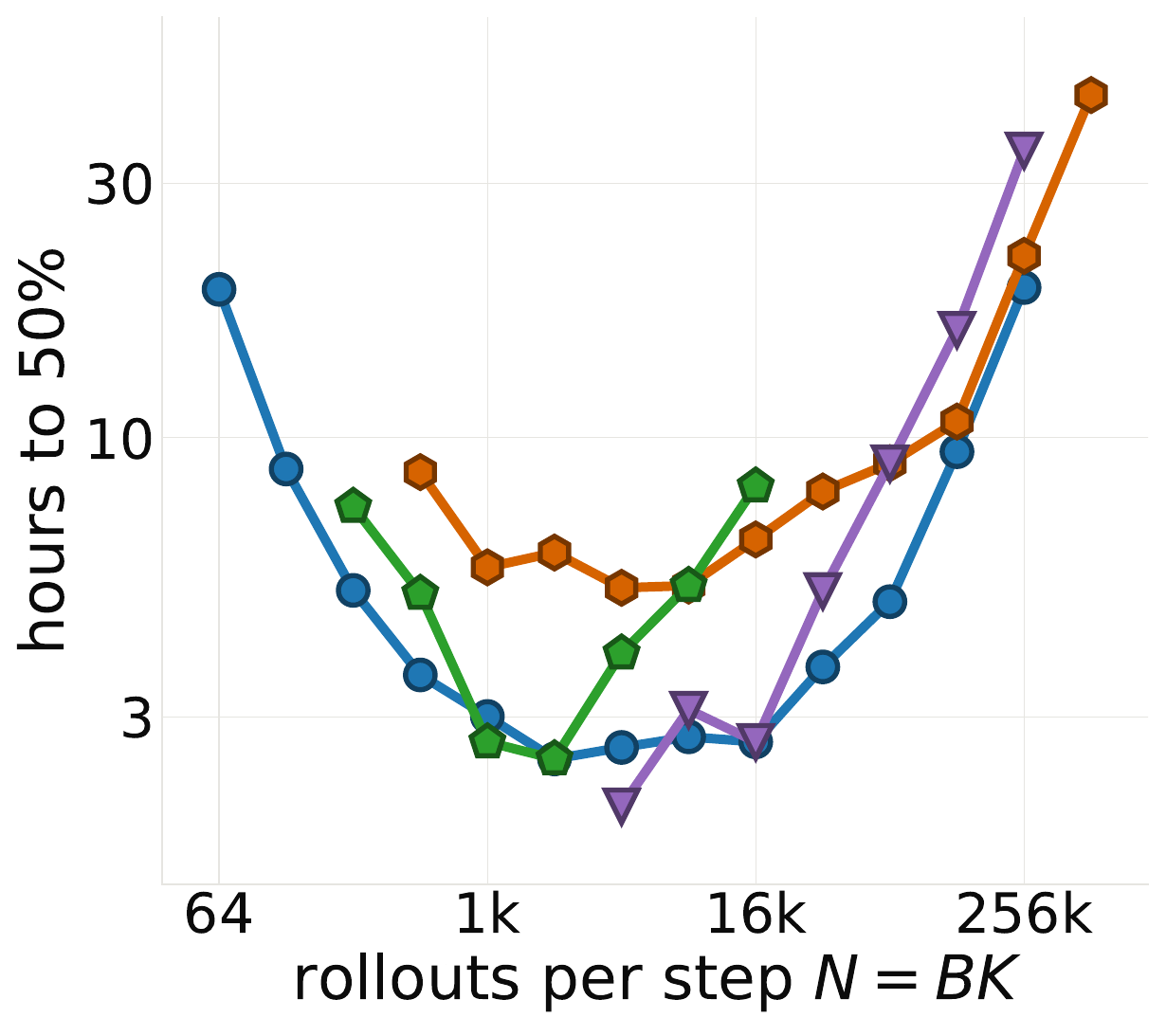}
    \caption{Wall-clock time to 50\%.}
    \label{fig:wallclock-hours}
  \end{subfigure}

  \vspace{0.4em}
  \includegraphics[width=0.86\linewidth]{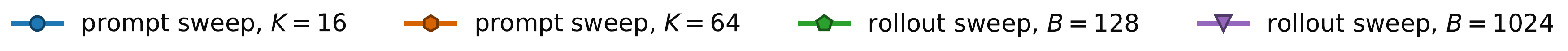}

  \caption{\textbf{Wall-clock time measurements. }(\textbf{\subref{fig:wallclock-gen},\subref{fig:wallclock-train}}) Seconds per step consumed by generation and optimization. Each point is the median over runs at that number of sequences. (\textbf{\subref{fig:wallclock-hours}}) Wall-clock hours to reach 50\% accuracy. Each point uses the fastest learning rate at that configuration.}
  \label{fig:wallclock}
\end{figure}

Our CBS measurements characterize how increasing batch size reduces the optimizer steps required to reach a target accuracy. These reductions translate into proportional wall-clock speedups only when sufficient parallel resources are available to keep the time per step approximately constant. We therefore also examine training time on a fixed four-GPU node. We consider generation time: the time spent generating rollouts, optimization time: the time spent computing gradients and updating the policy, and overall wall-clock time to 50\% target accuracy: the cumulative generation and optimization time required to reach the target. Since not all experiments run on the same GPUs, runs on H100 and A100 GPUs are converted with per-$N$ speed ratios measured on configurations run on both GPU types\footnote{H100: 0.9–1.3$\times$ an H200; A100: 1.3–1.8$\times$ for generation, 2.1–2.3$\times$ for optimization for time ratios. Five points of the $B=128$ rollout sweep ($K=1,2,4,8,32$) have no H200 run and are converted entirely.}.

Time to reach 50\% accuracy is non-monotonic in batch size. For the prompt sweep at \(K=16\), it decreases from approximately 19 hours at \(B=4\) to 2.5 hours at \(B=128\), remains between 2.5 and 2.8 hours through \(B=1024\), and increases at larger batches. The initial improvement comes predominantly from generation: between \(B=4\) and \(B=128\), cumulative generation time falls from 17 to 1.3 hours, whereas optimization time falls from 2 to 1.2 hours. Over this range, generation time per step grows much more slowly than the batch size, allowing larger batches to amortize generation costs across more rollouts. Above a few thousand rollouts per step, generation time grows approximately proportionally to batch size. This is likely in part due to the continuous batching size of 4096 in vLLM. Consequently, further reductions in optimizer steps yield little improvement in elapsed time while sample requirements remain approximately constant, and training time increases as sample efficiency deteriorates. Both generation and optimization contribute to this increase.

\subsection{The effect of KL regularization on CBS}
\label{subsec:kl-reg}

\begin{figure}[t]
    \centering
    \begin{subfigure}[t]{0.53\linewidth}
        \centering
        \includegraphics[width=\linewidth]{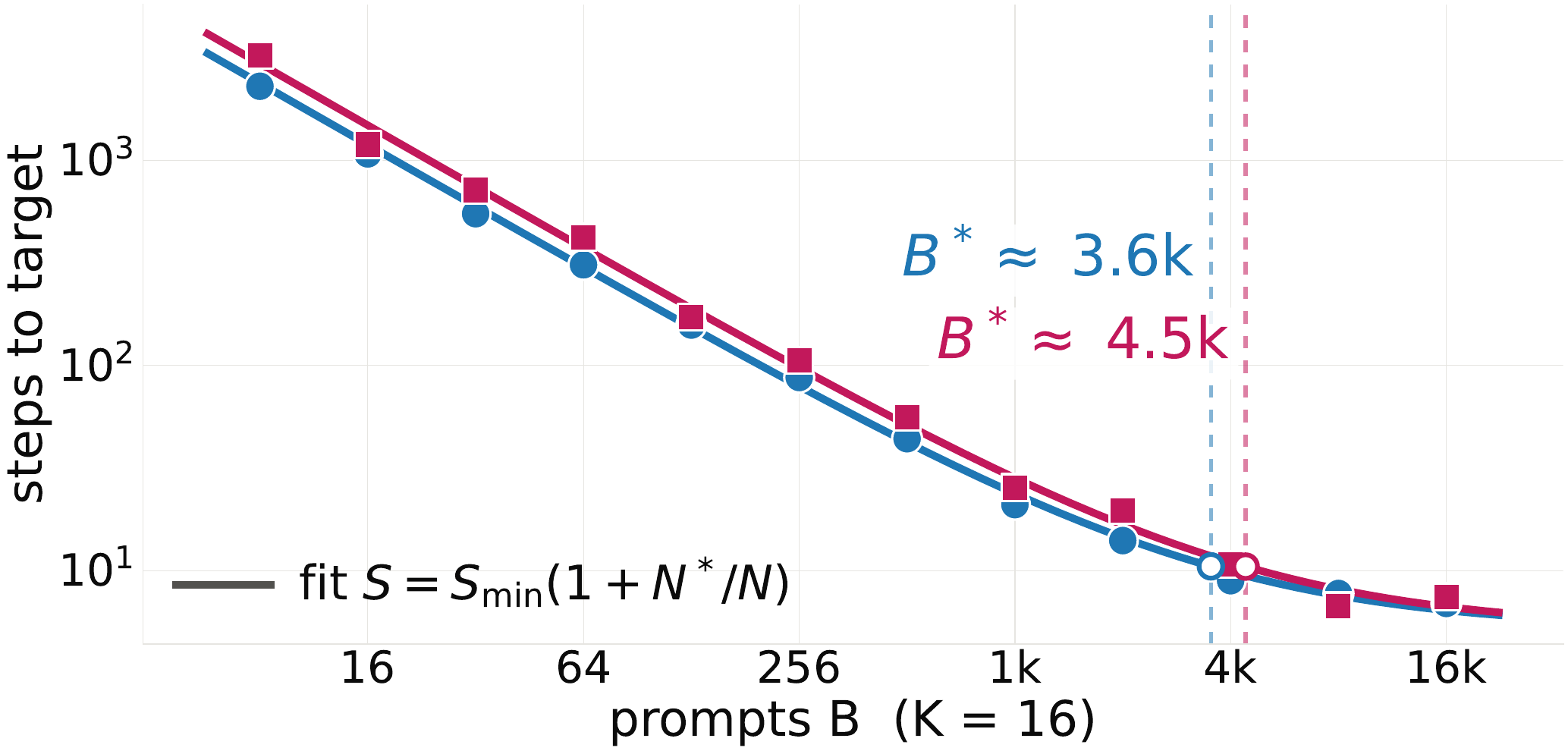}
        \caption{Steps to target.}
        \label{fig:kl-steps}
    \end{subfigure}\hfill
    \begin{subfigure}[t]{0.46\linewidth}
        \centering
        \includegraphics[width=\linewidth]{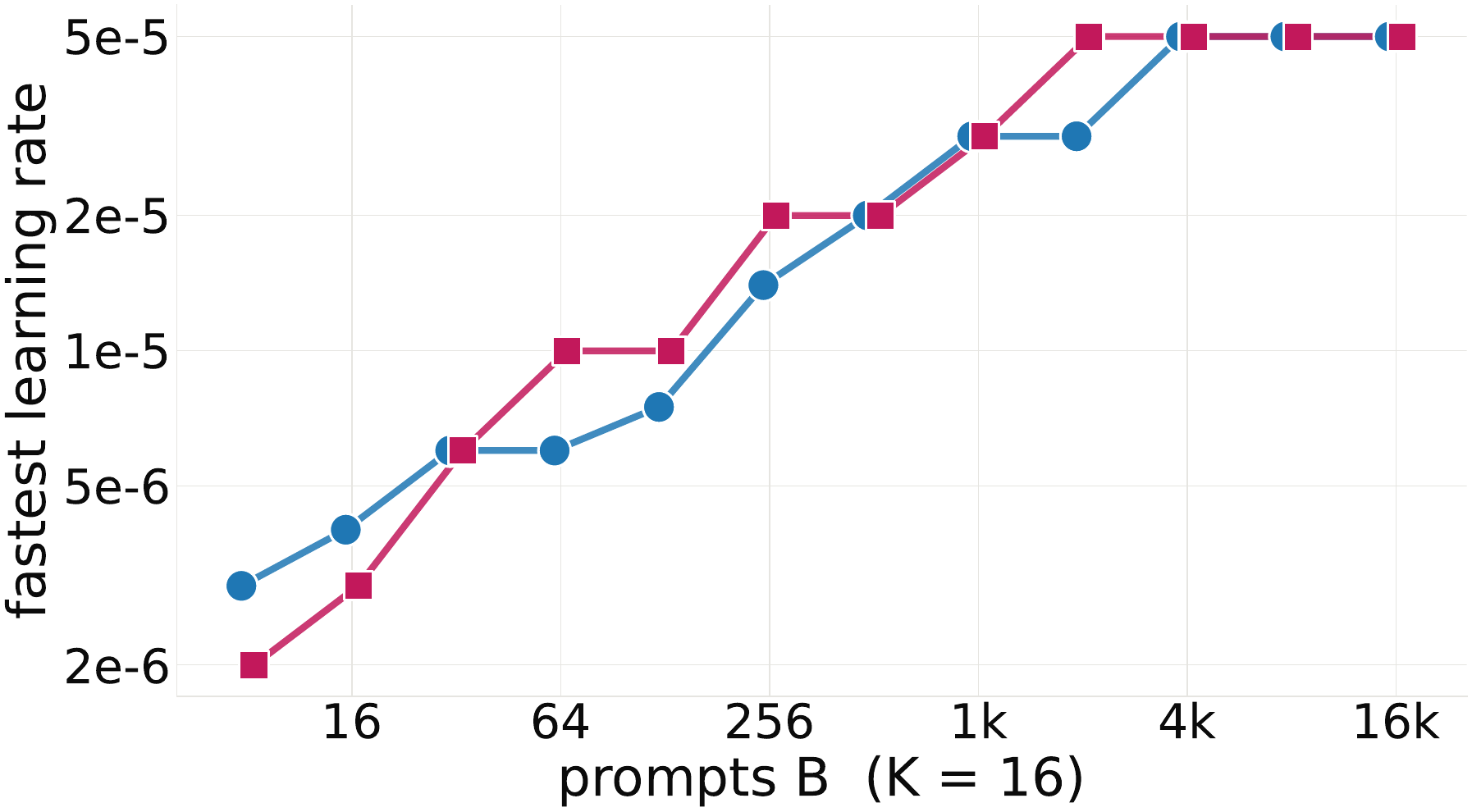}
        \caption{Fastest step size.}
        \label{fig:kl-lr}
    \end{subfigure}\\[2pt]
    \includegraphics[width=0.25\linewidth]{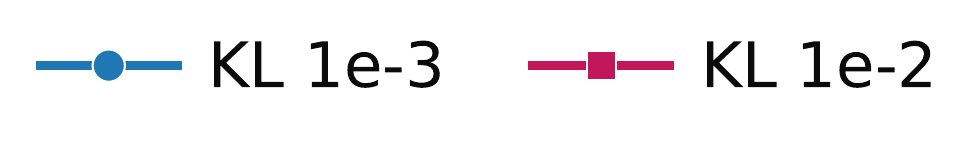}
    \caption{\textbf{Effect of the KL coefficient} at $K=16$.
    (\textbf{\subref{fig:kl-steps}})~Steps to the target accuracy at the fastest learning rate for each prompt batch size.    (\textbf{\subref{fig:kl-lr}})~The fastest learning rate at each batch size.}
    \label{fig:kl-stability}
\end{figure}

The GRPO training objective is usually supplemented by KL regularization toward the reference policy. Since regularization changes the objective, we consider to what extent it affects the CBS. We compare the prompt batch size sweep at fixed rollouts $(K=16)$ with KL coefficient $10^{-3}$ with a second sweep using a KL coefficient of $10^{-2}$. 
We report the results in Figure~\ref{fig:kl-stability}. We observe that at the fastest learning rate, the steps-to-target are largely similar (Figure~\ref{fig:kl-stability}a).
Furthermore, the fastest learning rate remains consistent
in the two settings
(dashed lines in Figure~\ref{fig:kl-stability}b).

\section{Related Work}
\textbf{RL for LLMs.}
While policy gradient methods \citep{NIPS1999_464d828b, kakade2001natural, schulman2015trust} have been used in many settings, the works of \citet{ouyang2022training, dai2023safe} have garnered significant attention for their application to LLM post-training. Various methods such as DPO \citep{rafailov2023direct}, PPO \citep{schulman2017proximal}, and GRPO \citep{shao2024deepseekmath} have been shown to be effective in improving accuracy on reasoning benchmarks. Recent work further extends this for compute efficient post-training~\citep{yu2025dapo, chen2025minimax, mohri2026cost}.

\textbf{Critical batch size.}
Several works have characterized CBS and related limits of mini-batch parallelism \citep{mccandlish2018empirical, shallue2019measuring, jain2018parallelizing}. \citet{shallue2019measuring} empirically characterize diminishing returns from large mini-batches across neural-network workloads, while \citet{jain2018parallelizing} theoretically analyze analogous limits in least-squares regression. \citet{mccandlish2018empirical} develop the noise-scale theory on which we base our analysis and include empirical findings for RL tasks (Atari and Dota), but do not consider RL for LLMs. \citet{zhang2025doescriticalbatchsize} and \citet{merrill2026critical} study the CBS of pretraining empirically and find that it grows with the amount of training data, a trend we also observe over the course of policy optimization (\S\ref{subsec:target-choice}).

\textbf{Batch size and compute allocation in LLM RL.}
ScaleRL \citep{arXiv2510.13786} provides empirical scaling laws for validation performance under increased rollout and training compute. \citet{gao2026prompt} study batch size, including the tradeoff between prompts and rollouts, jointly with prompt difficulty, and propose a prompt curriculum to improve RL training efficiency. \citet{li2026larger} explore when larger batches improve sample and wall-clock efficiency in RL settings, and \citet{Cheng2026isocompute} study compute-optimal allocation across prompts, rollouts, and sequential optimization steps. Our work instead focuses on the critical batch size itself: we decompose it into prompt- and rollout-level gradient noise and measure where step efficiency saturates along each axis.

\section{Discussion}

We formulate CBS for GRPO-style algorithms by decomposing gradient noise into prompt-level and rollout-level terms, and show that increasing the number of prompts can decrease both noise terms while increasing rollouts cannot decrease prompt-level noise. Through empirical analysis with Qwen2.5-Math-1.5B-Instruct \citep{yang2024qwen2} trained on DAPO, we characterize how scaling prompts and rollouts respectively affects the CBS. We additionally measure how optimal learning rate scales and observe that the CBS is consistent across both KL and quality of advantage estimates.

\textbf{Practical implications.} While our experiments are limited to one setting, our results suggest several practical takeaways. First, we find that the CBS is large along the prompt-axis, affording a high degree of data parallelism without losing sample efficiency.  
Additionally, the results on learning rate scaling and on the consistency of the CBS under KL regularization offer practical guidance for how to set training hyperparameters.

\textbf{Limitations and open questions.}
Our theoretical analysis assumes a curvature-limited SGD step,
while our experiments use standard adaptive optimizers like AdamW. Our analysis characterizes the optimal step size for a single update under a local quadratic surrogate model. Translating this result into the number of training steps requires additional assumptions and further analysis.
Hence, reconciling the noise-scale analysis with adaptive optimizers is 
an open direction for future work.
Further, due to compute constraints, 
most of our empirical analysis takes place over 
a single model and task. 
Understanding how the critical batch size scales with model and dataset size,
as has been done for pre-training, is an exciting next step.

\section{Acknowledgments}
We thank Bingbin Liu, Audrey Huang, Sunny Qin, and Kianté Brantley
for insightful feedback that shaped this work.
This work was enabled in part by a
gift from the Chan Zuckerberg Initiative Foundation to establish the Kempner Institute for the Study
of Natural and Artificial Intelligence.
DM is supported by a Simons Investigator Fellowship, NSF grant DMS-2134157, DARPA grant W911NF2010021,and DOE grant DE-SC0022199.
SK and DM acknowledge support from the Office of Naval Research under award N0001422-1-2377 and the National Science Foundation Grant under award \#IIS 2229881.

\newpage
\bibliographystyle{iclr2027_conference}
\bibliography{main}

\newpage
\appendix
\addtocontents{toc}{\protect\setcounter{tocdepth}{2}}
\renewcommand{\contentsname}{Appendix Contents}
\tableofcontents

\newpage
\section{Proofs}

\subsection{Proof of Theorem~\ref{thm:onpol-bcrit}}
\label{subsec:onpol-brit-proof}

\OnPolicyCBS*

\begin{proof*}
Let
\[
    \hat g(q)
    =
    \frac{1}{K}\sum_{k=1}^K g(q,o_k)
\]
denote the gradient contribution of a single prompt, where
$o_1,\ldots,o_K$ are sampled independently from
$\pi_{\theta_{\mathrm{old}}}(\cdot\mid q)$.
The stochastic gradient over $B$ independently sampled prompts is
\[
    \hat G_{B,K}
    =
    \frac{1}{B}\sum_{b=1}^B \hat g(q_b).
\]
Throughout, we assume the relevant second moments are finite.
By the definition of the population surrogate,
\[
    \E[\hat G_{B,K}]
    =
    \E_{q,o}[g(q,o)]
    =
    \nabla J(\theta_{\mathrm{old}})
    =
    G.
\]

Define the conditional mean gradient
\[
    \mu(q)
    =
    \E_{o\mid q}[g(q,o)].
\]
Because $A(q,o)$ is a fixed function of the prompt and rollout,
each $g(q,o_k)$ depends only on $q$ and $o_k$.
Conditional on $q$, these contributions are therefore independent
and identically distributed. Hence,
\[
    \E[\hat g(q)\mid q]
    =
    \mu(q),
    \qquad
    \Cov(\hat g(q)\mid q)
    =
    \frac{1}{K}\Cov_{o\mid q}(g(q,o)).
\]
Applying the law of total covariance gives
\begin{align*}
    \Cov(\hat g(q))
    &=
    \Cov_q\!\left(\E[\hat g(q)\mid q]\right)
    +
    \E_q\!\left[\Cov(\hat g(q)\mid q)\right] \\
    &=
    \Sigma_q
    +
    \frac{1}{K}\Sigma_{o\mid q}.
\end{align*}
Since the $B$ prompt groups are independent,
\[
    \Cov(\hat G_{B,K})
    =
    \frac{\Sigma_q}{B}
    +
    \frac{\Sigma_{o\mid q}}{BK}.
\]

Define the local quadratic model
\[
    Q(\delta)
    =
    J(\theta_{\mathrm{old}})
    +
    G^\top\delta
    -
    \frac{1}{2}\delta^\top C\delta,
    \qquad
    C=-\nabla^2 J(\theta_{\mathrm{old}}).
\]
For the stochastic ascent update
$\theta_{\mathrm{new}}
=\theta_{\mathrm{old}}+\epsilon\hat G_{B,K}$,
the expected improvement under this model is
\[
    \Delta_Q(\epsilon)
    :=
    \E\!\left[
        Q(\epsilon\hat G_{B,K})-Q(0)
    \right].
\]
Using $\E[\hat G_{B,K}]=G$, we have
\[
    \E[G^\top\hat G_{B,K}]
    =
    \|G\|^2.
\]
Moreover,
\begin{align*}
    \E[\hat G_{B,K}^\top C\hat G_{B,K}]
    &=
    \tr\!\left(
        C\,\E[\hat G_{B,K}\hat G_{B,K}^\top]
    \right) \\
    &=
    G^\top CG
    +
    \tr\!\left(C\,\Cov(\hat G_{B,K})\right) \\
    &=
    G^\top CG
    +
    \frac{\tr(C\Sigma_q)}{B}
    +
    \frac{\tr(C\Sigma_{o\mid q})}{BK}.
\end{align*}
Therefore,
\[
    \Delta_Q(\epsilon)
    =
    \epsilon\|G\|^2
    -
    \frac{\epsilon^2}{2}D_{B,K},
\]
where
\[
    D_{B,K}
    :=
    G^\top CG
    +
    \frac{\tr(C\Sigma_q)}{B}
    +
    \frac{\tr(C\Sigma_{o\mid q})}{BK}.
\]

\paragraph{Optimal step size and maximal expected improvement.}
Since $C\succeq0$, both trace terms are nonnegative.
Together with $G^\top CG>0$, this implies $D_{B,K}>0$.
Thus, $\Delta_Q(\epsilon)$ is strictly concave in $\epsilon$,
with unique maximizer
\[
    \epsilon_{\mathrm{opt}}(B,K)
    =
    \frac{\|G\|^2}{D_{B,K}}.
\]
By the definitions
\[
    \epsilon_{\max}
    =
    \frac{\|G\|^2}{G^\top CG},
    \qquad
    \sigma_{\mathrm{prompt}}^2
    =
    \frac{\tr(C\Sigma_q)}{G^\top CG},
    \qquad
    \sigma_{\mathrm{rollout}}^2
    =
    \frac{\tr(C\Sigma_{o\mid q})}{G^\top CG},
\]
we obtain
\[
    \epsilon_{\mathrm{opt}}(B,K)
    =
    \frac{\epsilon_{\max}}
    {1+\dfrac{\sigma_{\mathrm{prompt}}^2}{B}
      +\dfrac{\sigma_{\mathrm{rollout}}^2}{BK}}.
\]
For the noiseless update $\delta=\epsilon G$, the same calculation
gives the optimal step size $\epsilon_{\max}$.

Finally, substituting $\epsilon_{\mathrm{opt}}(B,K)$ into
$\Delta_Q$ gives
\[
    \Delta_Q\!\left(\epsilon_{\mathrm{opt}}(B,K)\right)
    =
    \frac{\|G\|^4}{2D_{B,K}}
    =
    \frac{1}{2}\,
    \epsilon_{\mathrm{opt}}(B,K)\,\|G\|^2.
\]
This establishes both claims.
\end{proof*}

\paragraph{Derivation of Corollary~\ref{cor:bcrit}.}
For fixed $K$, collect the noise terms over the common factor $1/B$:
\[
    1+\frac{\sigma_{\mathrm{prompt}}^2}{B}
      +\frac{\sigma_{\mathrm{rollout}}^2}{BK}
    =
    1+\frac{1}{B}
    \left(
        \sigma_{\mathrm{prompt}}^2
        +
        \frac{\sigma_{\mathrm{rollout}}^2}{K}
    \right).
\]
Comparing with
\[
    \epsilon_{\mathrm{opt}}(B,K)
    =
    \frac{\epsilon_{\max}}{1+\Bcrit(K)/B}
\]
yields
\[
    \Bcrit(K)
    =
    \sigma_{\mathrm{prompt}}^2
    +
    \frac{\sigma_{\mathrm{rollout}}^2}{K}.
\]

For fixed $B$, factor the denominator as
\[
    1+\frac{\sigma_{\mathrm{prompt}}^2}{B}
      +\frac{\sigma_{\mathrm{rollout}}^2}{BK}
    =
    \left(1+\frac{\sigma_{\mathrm{prompt}}^2}{B}\right)
    \left(1+\frac{\Kcrit(B)}{K}\right),
\]
where
\[
    \Kcrit(B)
    =
    \frac{\sigma_{\mathrm{rollout}}^2}
         {B+\sigma_{\mathrm{prompt}}^2}.
\]
Consequently,
\[
    \epsilon_{\mathrm{opt}}(B,K)
    =
    \frac{\epsilon'_{\max}(B)}
         {1+\Kcrit(B)/K},
    \qquad
    \epsilon'_{\max}(B)
    =
    \frac{\epsilon_{\max}}
         {1+\sigma_{\mathrm{prompt}}^2/B}.
\]
The quantity $\epsilon'_{\max}(B)$ is the limiting optimal step
size as $K\to\infty$ at fixed $B$. It satisfies
$\epsilon'_{\max}(B)\leq\epsilon_{\max}$, with strict inequality
when $\sigma_{\mathrm{prompt}}^2>0$.

\subsection{Proof of Corollary~\ref{cor:advantage}}
\label{subsec:rloo-proof}

\AdvantageEstimation*

\begin{proof*}
We retain the sampling and curvature assumptions of
Theorem~\ref{thm:onpol-bcrit}, and assume that all moments below
are finite. Fix a prompt $q$ and sample $K\geq2$ conditionally
independent rollouts. For each rollout, write
\[
    A_k=r_k-\E[r_k\mid q],
    \qquad
    \hat A_k=A_k+\xi_k,
    \qquad
    \xi_k=-\frac{1}{K-1}\sum_{j\ne k}A_j.
\]
Assume that rollout length is fixed conditional on $q$.

Define the length-normalized score of rollout $o_k$ by
\[
s_k
:=
\left.
\frac{1}{L(o_k)}
\sum_{\ell=1}^{L(o_k)}
\nabla_\theta \log \pi_\theta(t_{k,\ell}\mid q,t_{k,<\ell})
\right|_{\theta=\theta_{\mathrm{old}}}.
\]
Since rollout length is fixed conditional on $q$, the score
identity gives $\mathbb{E}[s_k\mid q]=0$. 
Define
\[
    \mu(q)=\E[A_k s_k\mid q],
    \qquad
    \sigma_r^2(q)=\E[A_k^2\mid q],
    \qquad
    F(q)=\E[s_k s_k^\top\mid q].
\]

\paragraph{Unbiasedness and estimator decomposition.}
Decompose the per-prompt estimator as
\[
    \hat g_{\mathrm{RLOO}}(q)
    =
    \underbrace{\frac1K\sum_{k=1}^K A_k s_k}
                _{\hat g_\star(q)}
    +
    \underbrace{\frac1K\sum_{k=1}^K \xi_k s_k}
                _{e(q)}.
\]
Conditional on $q$, $\xi_k$ is independent of $(A_k,s_k)$,
with mean zero and variance $\sigma_r^2(q)/(K-1)$.
Consequently,
\[
    \E[e(q)\mid q]=0,
    \qquad
    \E[\hat g_{\mathrm{RLOO}}(q)\mid q]=\mu(q),
\]
and
\[
    \Cov(\hat g_\star(q)\mid q)
    =
    \frac{\Cov(A_k s_k\mid q)}{K}.
\]

\paragraph{Covariance of the baseline-estimation error.}
Since $\E[\xi_k s_k\mid q]=0$, conditional independence gives
\[
    \Cov(\xi_k s_k\mid q)
    =
    \E[\xi_k^2\mid q]\E[s_k s_k^\top\mid q]
    =
    \frac{\sigma_r^2(q)F(q)}{K-1}.
\]
For $k\ne\ell$, let
$U=\sum_{j\notin\{k,\ell\}}A_j$, so that
\[
    \xi_k=-\frac{A_\ell+U}{K-1},
    \qquad
    \xi_\ell=-\frac{A_k+U}{K-1}.
\]
Here $U$ is conditionally independent of rollouts $k,\ell$
and has conditional mean zero. Expanding the product gives
\[
    \Cov(\xi_k s_k,\xi_\ell s_\ell\mid q)
    =
    \frac{\mu(q)\mu(q)^\top}{(K-1)^2}.
\]
Indeed, the terms linear in $U$ vanish because
$\E[U\mid q]=0$, and the $U^2$ term vanishes because
$\E[s_k\mid q]=\E[s_\ell\mid q]=0$.
The remaining term factors as
\[
    \E[A_k A_\ell s_k s_\ell^\top\mid q]
    =
    \E[A_k s_k\mid q]\E[A_\ell s_\ell\mid q]^\top.
\]
Summing the $K$ diagonal and $K(K-1)$ off-diagonal terms yields
\begin{align*}
    \Cov(e(q)\mid q)
    &=
    \frac{1}{K^2}
    \left(
        \frac{K\sigma_r^2(q)F(q)}{K-1}
        +
        \frac{K(K-1)\mu(q)\mu(q)^\top}{(K-1)^2}
    \right) \\
    &=
    \frac{\sigma_r^2(q)F(q)+\mu(q)\mu(q)^\top}
         {K(K-1)}.
\end{align*}

The cross-covariance between $\hat g_\star(q)$ and $e(q)$
vanishes. For matching indices, independence and
$\E[\xi_k\mid q]=0$ give
\[
    \Cov(A_k s_k,\xi_k s_k\mid q)=0.
\]
For $k\ne\ell$, expanding $\xi_\ell$ gives
\[
    \Cov(A_k s_k,\xi_\ell s_\ell\mid q)
    =
    -\frac{
        \E[A_k^2s_k\mid q]\E[s_\ell\mid q]^\top
    }{K-1}
    =0,
\]
where the remaining terms vanish by conditional independence
and centering. Therefore,
\[
    \Cov(\hat g_{\mathrm{RLOO}}(q)\mid q)
    =
    \frac{\Cov(A_k s_k\mid q)}{K}
    +
    \frac{\sigma_r^2(q)F(q)+\mu(q)\mu(q)^\top}
         {K(K-1)}.
\]

\paragraph{Covariance across prompts.}
Let $\Sigma_q$ and $\Sigma_{o\mid q}$ be the covariance
components defined using the population-centered advantage
$A(q,o)=r(q,o)-\E_{o\mid q}[r(q,o)]$, and define
\[
    \Sigma_{\mathrm{RLOO}}
    =
    \E_q\!\left[
        \sigma_r^2(q)F(q)+\mu(q)\mu(q)^\top
    \right].
\]
Since the conditional mean remains $\mu(q)$, the law of total
covariance gives
\[
    \Cov(\hat g_{\mathrm{RLOO}}(q))
    =
    \Sigma_q
    +
    \frac{\Sigma_{o\mid q}}{K}
    +
    \frac{\Sigma_{\mathrm{RLOO}}}{K(K-1)}.
\]
For
\[
    \hat G_{\mathrm{RLOO}}
    =
    \frac1B\sum_{b=1}^B\hat g_{\mathrm{RLOO}}(q_b),
\]
independence of the prompt groups therefore yields
\[
    \E[\hat G_{\mathrm{RLOO}}]=G,
    \qquad
    \Cov(\hat G_{\mathrm{RLOO}})
    =
    \frac{\Sigma_q}{B}
    +
    \frac{\Sigma_{o\mid q}}{BK}
    +
    \frac{\Sigma_{\mathrm{RLOO}}}{BK(K-1)}.
\]

\paragraph{Optimal step size and critical prompt count.}
We evaluate the RLOO update under the same population quadratic
model as in Theorem~\ref{thm:onpol-bcrit}, with gradient $G$
and curvature $C$. Since the estimator remains unbiased,
the same optimization gives
\[
    \epsilon_{\mathrm{opt}}^{\mathrm{RLOO}}(B,K)
    =
    \frac{\|G\|^2}{
        G^\top CG
        +\tr\!\left(C\,\Cov(\hat G_{\mathrm{RLOO}})\right)
    }.
\]
Define
\[
    \sigma_{\mathrm{RLOO}}^2
    =
    \frac{\tr(C\Sigma_{\mathrm{RLOO}})}{G^\top CG}.
\]
Using the definitions of $\epsilon_{\max}$,
$\sigma_{\mathrm{prompt}}^2$, and
$\sigma_{\mathrm{rollout}}^2$, we obtain
\[
    \epsilon_{\mathrm{opt}}^{\mathrm{RLOO}}(B,K)
    =
    \frac{\epsilon_{\max}}{
        1+\dfrac1B
        \left(
            \sigma_{\mathrm{prompt}}^2
            +\dfrac{\sigma_{\mathrm{rollout}}^2}{K}
            +\dfrac{\sigma_{\mathrm{RLOO}}^2}{K(K-1)}
        \right)
    }.
\]
Identifying the coefficient of $1/B$ gives the exact expression
\[
    \Bcrit^{\mathrm{RLOO}}(K)
    =
    \sigma_{\mathrm{prompt}}^2
    +
    \frac{\sigma_{\mathrm{rollout}}^2}{K}
    +
    \frac{\sigma_{\mathrm{RLOO}}^2}{K(K-1)}.
\]
Finally, $\Sigma_{\mathrm{RLOO}}\succeq0$ and $C\succeq0$
imply $\sigma_{\mathrm{RLOO}}^2\geq0$.
At a fixed policy, this coefficient is independent of $K$,
so the additional term is nonnegative and
$\mathcal O(K^{-2})$ as $K\to\infty$.
\end{proof*}

\section{Experiment Details}
\label{app:exp_details}

This appendix records the model, data, training configuration, hyperparameter sweeps, and measurement protocol behind every figure in the paper. All runs use the verl library~\citep{sheng2024hybridflow} and were launched from a single script per experiment family; the values below are taken from the launch scripts and the logged run configurations. 

\subsection{Model, data, and evaluation}
\label{app:setup}

\begin{table}[ht]
\centering
\small
\begin{tabular}{@{}p{0.31\linewidth} p{0.63\linewidth}@{}}
\toprule
Model & Qwen2.5-Math-1.5B-Instruct~\citep{yang2024qwen2} \\
Training prompts & DAPO-Math~\citep{yu2025dapo}, 17{,}917 problems, integer answers \\
Evaluation set & AIME 1983--2024~\citep{aime_1983_2024}, 933 problems \\
System prompt & ``Please reason step by step, and put your final answer within \texttt{\textbackslash boxed\{\}}.'' \\
Reward & Rule-based verifier: 1 if the boxed answer matches the reference, else 0 \\
Metric & \texttt{mean@1}: one sampled response per problem at temperature 1.0 \\
Maximum prompt / response length & 1{,}024 / 3{,}072 tokens (overlong prompts filtered, left truncation) \\
Sequence length used for token counts & 4{,}096 tokens (the prompt plus response budget) \\
\bottomrule
\end{tabular}
\caption{Model, data, and evaluation.}
\label{tab:setup}
\end{table}

Training prompts are sampled without replacement within an epoch and reshuffled between epochs. Each validation pass samples one response per AIME problem, and scores it.\texttt{mean@1} is the fraction of the 933 problems answered correctly. The measured mean response length is about 900 tokens.

\subsection{Training configuration}
\label{app:training}

\begin{table}[h]
\centering
\small
\begin{tabular}{@{}l p{0.70\linewidth}@{}}
\toprule
Algorithm & GRPO~\citep{shao2024deepseekmath}, fully on-policy (one optimizer step per batch of rollouts). We use gradient accumulation to allow for one full-batch optimizer step.  \\
Advantage & Group-relative, mean-centered and standard-deviation-normalized within each prompt \\
Policy loss & PPO objective (no clipping since we train on-policy), token-mean aggregation \\
KL regularization & Loss term against the initial policy, low-variance estimator, coefficient $10^{-3}$ ($10^{-2}$ in the KL study) \\
Entropy bonus & None \\
Optimizer & AdamW~\citep{kingma2014adam}, $\beta = (0.9, 0.999)$, weight decay $0.01$, gradient clipping at norm 1 \\
Learning rate & Constant, no warmup; swept per batch size (Appendix~\ref{app:sweeps}) \\
Rollout sampling & vLLM, temperature 1.0, top-$p$ 1.0, no top-$k$ \\
Precision and parallelism & bf16, FSDP over 4 GPUs, gradient checkpointing, dynamic token-length batching (32{,}768 tokens per GPU) \\
Hardware & One node with 4 NVIDIA H100, A100, or H200 GPUs per run \\
\bottomrule
\end{tabular}
\caption{Training configuration shared by all experiments.}
\label{tab:training}
\end{table}

\subsection{Hyperparameter sweeps}
\label{app:sweeps}

Every point in Figures~\ref{fig:main}--\ref{fig:further} is the fastest run to the target among the learning rates tried at
that configuration, with the KL coefficient at $10^{-3}$ unless a figure states otherwise. Tables~\ref{tab:sweep-prompts}--\ref{tab:sweep-kl}
list the learning rates run in the prompt sweeps, the rollout sweeps and the KL sweep; those of the upsampling sweep are given with Table~\ref{tab:cross-upsampling}.

\begin{table}[h]
\centering
\small
\begin{tabular}{r>{\raggedright\arraybackslash}p{0.50\linewidth}>{\raggedright\arraybackslash}p{0.345\linewidth}}
\toprule
$B$ & $K=16$ & $K=64$ \\
\midrule
4 & 5e-7, \textbf{1e-6} & -- \\
8 & 1e-6, 2e-6, \textbf{3e-6}, 4e-6, 8e-6, 1.2e-5, 1.6e-5 & \textbf{2.5e-6} \\
16 & 1e-6, 1.5e-6, 3e-6, \textbf{4e-6}, 6e-6, 1.6e-5 & \textbf{3.5e-6} \\
32 & 1e-6, 1.6e-6, 2.2e-6, 3e-6, 4e-6, 5.5e-6, \textbf{6e-6}, 8e-6, 1.2e-5, 1.6e-5, 3.2e-5 & \textbf{5e-6} \\
64 & 2.2e-6, 3e-6, 4e-6, 5.5e-6, \textbf{6e-6}, 1e-5, 1.6e-5, 3.2e-5, 6.4e-5 & 3.5e-6, \textbf{7e-6} \\
128 & 2.8e-6, 4e-6, 5.5e-6, \textbf{7.5e-6}, 1e-5, 1.8e-5, 3.2e-5 & 5e-6, \textbf{1e-5}, 2e-5 \\
256 & 2.5e-6, 3.5e-6, 5e-6, 7e-6, 1e-5, \textbf{1.4e-5}, 2e-5, 3.2e-5, 8e-5 & 4.6e-6, 1e-5, \textbf{1.4e-5}, 2.8e-5, 4.2e-5 \\
512 & 3e-6, 5e-6, 7e-6, 1e-5, 1.5e-5, \textbf{2e-5}, 3.2e-5, 5e-5 & 6.6e-6, 1e-5, \textbf{2e-5}, 4e-5, 6.1e-5 \\
1{,}024 & 5e-6, 1e-5, 1.5e-5, 2e-5, \textbf{3e-5}, 5e-5 & 1.4e-5, \textbf{2.8e-5}, 5.6e-5 \\
2{,}048 & 5e-6, 1e-5, 2e-5, \textbf{3e-5}, 5e-5, 8e-5 & 2e-5, \textbf{4e-5}, 8e-5 \\
4{,}096 & 1e-5, 2e-5, 3e-5, \textbf{5e-5}, 1e-4 & 2.8e-5, \textbf{5.6e-5}, 1.1e-4 \\
8{,}192 & 1e-5, 2e-5, 3e-5, \textbf{5e-5}, 1e-4 & 5.6e-5, \textbf{8e-5}, 1.1e-4 \\
16{,}384 & 1.5e-5, 2.5e-5, \textbf{5e-5}, 1e-4 & -- \\
\bottomrule
\end{tabular}
\caption{Prompt sweep: learning rates run at each number of prompts $B$, with $K=16$ and $K=64$ rollouts per prompt (KL coefficient $10^{-3}$; Figures~\ref{fig:sweeps}, \ref{fig:lr-scaling}, \ref{fig:lr-prompt-sweep} and~\ref{fig:further}). The fastest learning rate to 50\% at each configuration is in bold.}
\label{tab:sweep-prompts}
\end{table}

\begin{table}[h]
\centering
\small
\begin{tabular}{r>{\raggedright\arraybackslash}p{0.50\linewidth}>{\raggedright\arraybackslash}p{0.345\linewidth}}
\toprule
$K$ & $B=128$ & $B=1024$ \\
\midrule
2 & 1e-6, \textbf{3e-6}, 1e-5 & -- \\
4 & 1e-6, \textbf{3e-6}, 1e-5 & 5e-6, 1e-5, \textbf{2e-5}, 5e-5 \\
8 & 1e-6, 3e-6, \textbf{1e-5}, 3e-5, 1e-4 & 5e-6, 1e-5, \textbf{2e-5}, 5e-5 \\
16 & 4e-6, 5.5e-6, \textbf{7.5e-6}, 1e-5, 1.8e-5, 3.2e-5 & 5e-6, 1e-5, 1.5e-5, 2e-5, \textbf{3e-5}, 5e-5 \\
32 & 5e-6, \textbf{1e-5}, 2e-5 & 1e-5, 2e-5, \textbf{3e-5}, 5e-5 \\
64 & 5e-6, \textbf{1e-5}, 2e-5 & 1.4e-5, \textbf{2.8e-5}, 5.6e-5 \\
128 & 3e-6, \textbf{1e-5}, 3e-5 & 1e-5, 2e-5, \textbf{3e-5}, 5e-5 \\
256 & -- & 2e-5, 3e-5, \textbf{5e-5}, 8e-5 \\
\bottomrule
\end{tabular}
\caption{Rollout sweep: learning rates run at each number of rollouts per prompt $K$, with $B=128$ and $B=1024$ prompts (KL coefficient $10^{-3}$; Figures~\ref{fig:sweeps}, \ref{fig:upsampling}, \ref{fig:lr-rollout-sweep} and~\ref{fig:further}). The fastest learning rate to 50\% at each configuration is in bold.}
\label{tab:sweep-rollouts}
\end{table}

\begin{table}[h]
\centering
\small
\begin{tabular}{r>{\raggedright\arraybackslash}p{0.50\linewidth}>{\raggedright\arraybackslash}p{0.345\linewidth}}
\toprule
$B$ & KL $10^{-3}$ & KL $10^{-2}$ \\
\midrule
8 & 1e-6, 2e-6, \textbf{3e-6}, 4e-6, 8e-6, 1.2e-5, 1.6e-5 & 1e-6, \textbf{2e-6}, 4e-6, 8e-6 \\
16 & 1e-6, 1.5e-6, 3e-6, \textbf{4e-6}, 6e-6, 1.6e-5 & 2e-6, \textbf{3e-6}, 4e-6, 6e-6 \\
32 & 1e-6, 1.6e-6, 2.2e-6, 3e-6, 4e-6, 5.5e-6, \textbf{6e-6}, 8e-6, 1.2e-5, 1.6e-5, 3.2e-5 & 4e-6, \textbf{6e-6}, 1.2e-5 \\
64 & 2.2e-6, 3e-6, 4e-6, 5.5e-6, \textbf{6e-6}, 1e-5, 1.6e-5, 3.2e-5, 6.4e-5 & 6e-6, \textbf{1e-5}, 2e-5 \\
128 & 2.8e-6, 4e-6, 5.5e-6, \textbf{7.5e-6}, 1e-5, 1.8e-5, 3.2e-5 & 5e-6, \textbf{1e-5}, 2e-5 \\
256 & 2.5e-6, 3.5e-6, 5e-6, 7e-6, 1e-5, \textbf{1.4e-5}, 2e-5, 3.2e-5, 8e-5 & 5e-6, \textbf{2e-5}, 3e-5 \\
512 & 3e-6, 5e-6, 7e-6, 1e-5, 1.5e-5, \textbf{2e-5}, 3.2e-5, 5e-5 & 5e-6, 1e-5, \textbf{2e-5} \\
1{,}024 & 5e-6, 1e-5, 1.5e-5, 2e-5, \textbf{3e-5}, 5e-5 & 2e-5, \textbf{3e-5}, 5e-5, 1e-4 \\
2{,}048 & 5e-6, 1e-5, 2e-5, \textbf{3e-5}, 5e-5, 8e-5 & 1e-5, 2e-5, 3e-5, \textbf{5e-5}, 1e-4 \\
4{,}096 & 1e-5, 2e-5, 3e-5, \textbf{5e-5}, 1e-4 & 3e-5, \textbf{5e-5}, 1e-4 \\
8{,}192 & 1e-5, 2e-5, 3e-5, \textbf{5e-5}, 1e-4 & 3e-5, \textbf{5e-5}, 1e-4 \\
16{,}384 & 1.5e-5, 2.5e-5, \textbf{5e-5}, 1e-4 & 3e-5, \textbf{5e-5}, 1e-4 \\
\bottomrule
\end{tabular}
\caption{KL sweep at $K=16$: learning rates run at each $B$ with KL coefficient $10^{-3}$ (as in Table~\ref{tab:sweep-prompts}) and $10^{-2}$ (Figure~\ref{fig:kl-stability}). The fastest learning rate to 50\% at each configuration is in bold.}
\label{tab:sweep-kl}
\end{table}

\subsection{Upsampling implementation}
\label{app:upsampling-impl}

In the upsampling experiment the rollout worker generates $N = 64$ responses per prompt and the group-relative advantage of every response is computed from all 64, exactly as in standard GRPO with $K = 64$. Before the policy update, $K$ of the 64 responses of each prompt are selected uniformly at random without replacement, using a generator seeded by the step index, and only the $128 K$ selected sequences, carrying their 64-sample advantages, are passed to the actor. The mini-batch size is set to the number of trained sequences so that the loss normalization is identical to a standard run with $K$ rollouts. The two arms therefore differ only in the rollouts used to estimate the advantage.

\subsection{Measuring the critical batch size}
\label{app:protocol}

For each run we take the logged validation trajectory and record the first optimizer step at which \texttt{mean@1} reaches the target, linearly interpolated between the two bracketing evaluations. No reported crossing is interpolated from the step-0 evaluation. The interpolation is only as fine as the evaluation cadence, which ranged from every step to every 25 steps; Tables~\ref{tab:cross-prompts}--\ref{tab:cross-upsampling} give the steps to 50\% and the validation interval of every reported run. The main reason we do not evaluate every step is due to computational constraints.

In the $K=64$ sweep at $B \ge 512$, where the target was reached within the first 25-step interval, we reran with validation at every step and report only the reruns. For each configuration the reported steps-to-target is the minimum over all runs in that cell, that is, over the learning-rate grid at KL coefficient $10^{-3}$ (Appendix~\ref{app:sweeps}). Critical batch sizes are obtained by fitting $S = S_{\min}(1 + N^*/N)$ to these points by least squares in $\log S$. We report $N^*$ (or $B^* = N^*/K$, $K^* = N^*/B$) as the critical batch size: at $N = N^*$ the fit predicts $2S_{\min}$ steps and twice the small-batch data requirement $S_{\min}N^*$. For Figure~\ref{fig:further}a the fit is repeated for all targets considered; the training tokens attributed to a target are $S_{\min} N^*$ sequences, the data needed in the small-batch limit, times 4{,}096 tokens, the maximum sequence length, so they are an upper bound.

\begin{table}[ht]
\centering
\small
\setlength{\tabcolsep}{4.5pt}
    \begin{minipage}[t]{0.485\linewidth}
        \centering
        \begin{tabular}{rrrrr}
        \toprule
        $B$ & \multicolumn{2}{c}{$K=16$} & \multicolumn{2}{c}{$K=64$} \\
        \cmidrule(lr){2-3}\cmidrule(lr){4-5}
         & steps & val.\ every & steps & val.\ every \\
        \midrule
        4 & 5{,}674 & 25 & -- & -- \\
        8 & 2{,}294 & 25 & 1{,}284 & 25 \\
        16 & 1{,}074 & 25 & 587 & 25 \\
        32 & 549 & 25 & 364 & 25 \\
        64 & 309 & 25 & 163 & 25 \\
        128 & 157 & 5 & 86.9 & 25 \\
        256 & 87.3 & 5 & 49.6 & 25 \\
        512 & 43.9 & 1 & 29.1 & 1 \\
        1{,}024 & 21.0 & 1 & 15.0 & 1 \\
        2{,}048 & 14.0 & 1 & 8.8 & 1 \\
        4{,}096 & 8.9 & 1 & 7.5 & 1 \\
        8{,}192 & 7.7 & 1 & 6.6 & 1 \\
        16{,}384 & 6.9 & 1 & -- & -- \\
        \bottomrule
        \end{tabular}
        \caption{Prompt sweep: steps to 50\% of the reported run at each $B$ (the fastest over the learning rates in Table~\ref{tab:sweep-prompts}) and the interval, in steps, at which that run was validated.}
        \label{tab:cross-prompts}
    \end{minipage}\hfill
    \begin{minipage}[t]{0.485\linewidth}
        \centering
        \begin{tabular}{rrrrr}
        \toprule
        $K$ & \multicolumn{2}{c}{$B=128$} & \multicolumn{2}{c}{$B=1024$} \\
        \cmidrule(lr){2-3}\cmidrule(lr){4-5}
         & steps & val.\ every & steps & val.\ every \\
        \midrule
        2 & 1{,}517 & 25 & -- & -- \\
        4 & 771 & 25 & 64.0 & 5 \\
        8 & 289 & 25 & 47.0 & 5 \\
        16 & 157 & 5 & 21.0 & 1 \\
        32 & 125 & 25 & 19.8 & 5 \\
        64 & 86.9 & 25 & 15.0 & 1 \\
        128 & 61.7 & 25 & 12.8 & 1 \\
        256 & -- & -- & 11.2 & 1 \\
        \bottomrule
        \end{tabular}
        \caption{Rollout sweep: steps to 50\% of the reported run at each $K$ and the interval, in steps, at which it was validated (learning rates in Table~\ref{tab:sweep-rollouts}).}
        \label{tab:cross-rollouts}
    \end{minipage}
\end{table}

\begin{table}[ht]
\centering
\small
\setlength{\tabcolsep}{4.5pt}
    \begin{minipage}[t]{0.485\linewidth}
        \centering
        \begin{tabular}{rrrrr}
        \toprule
        $B$ & \multicolumn{2}{c}{KL $10^{-3}$} & \multicolumn{2}{c}{KL $10^{-2}$} \\
        \cmidrule(lr){2-3}\cmidrule(lr){4-5}
         & steps & val.\ every & steps & val.\ every \\
        \midrule
        8 & 2{,}294 & 25 & 3{,}245 & 25 \\
        16 & 1{,}074 & 25 & 1{,}193 & 25 \\
        32 & 549 & 25 & 716 & 25 \\
        64 & 309 & 25 & 422 & 25 \\
        128 & 157 & 5 & 172 & 25 \\
        256 & 87.3 & 5 & 106 & 25 \\
        512 & 43.9 & 1 & 56.1 & 25 \\
        1{,}024 & 21.0 & 1 & 25.4 & 10 \\
        2{,}048 & 14.0 & 1 & 19.7 & 5 \\
        4{,}096 & 8.9 & 1 & 10.7 & 1 \\
        8{,}192 & 7.7 & 1 & 6.7 & 1 \\
        16{,}384 & 6.9 & 1 & 7.5 & 1 \\
        \bottomrule
        \end{tabular}
        \caption{KL sweep at $K=16$: steps to 50\% of the reported run at each $B$ and the interval, in steps, at which it was validated (learning rates in Table~\ref{tab:sweep-kl}).}
        \label{tab:cross-kl}
    \end{minipage}\hfill
    \begin{minipage}[t]{0.485\linewidth}
        \centering
        \begin{tabular}{rrrr}
        \toprule
        $K$ trained & learning rate & steps & val.\ every \\
        \midrule
        2 & 3e-6 & 1{,}023 & 25 \\
        4 & 1e-5 & 750 & 25 \\
        8 & 1e-5 & 292 & 25 \\
        16 & 1e-5 & 164 & 25 \\
        32 & 1e-5 & 116 & 25 \\
        \bottomrule
        \end{tabular}
        \caption{Upsampling sweep at $B=128$ (64 rollouts generated per prompt, $K$ trained; KL coefficient $10^{-3}$; Figure~\ref{fig:upsampling}): fastest learning rate, steps to 50\%, and validation interval of the reported run at each $K$. Learning rates run: $3 \times 10^{-6}$ and $10^{-5}$ at every $K$, $3 \times 10^{-5}$ at $K \ge 8$, and $10^{-6}$ at $K = 2$.}
        \label{tab:cross-upsampling}
    \end{minipage}
\end{table}

\section{Training trajectories}
\label{app:trajectories}

\begin{figure}[ht]
    \centering
    \begin{minipage}[t]{0.485\linewidth}
        \centering
        \includegraphics[width=\linewidth]{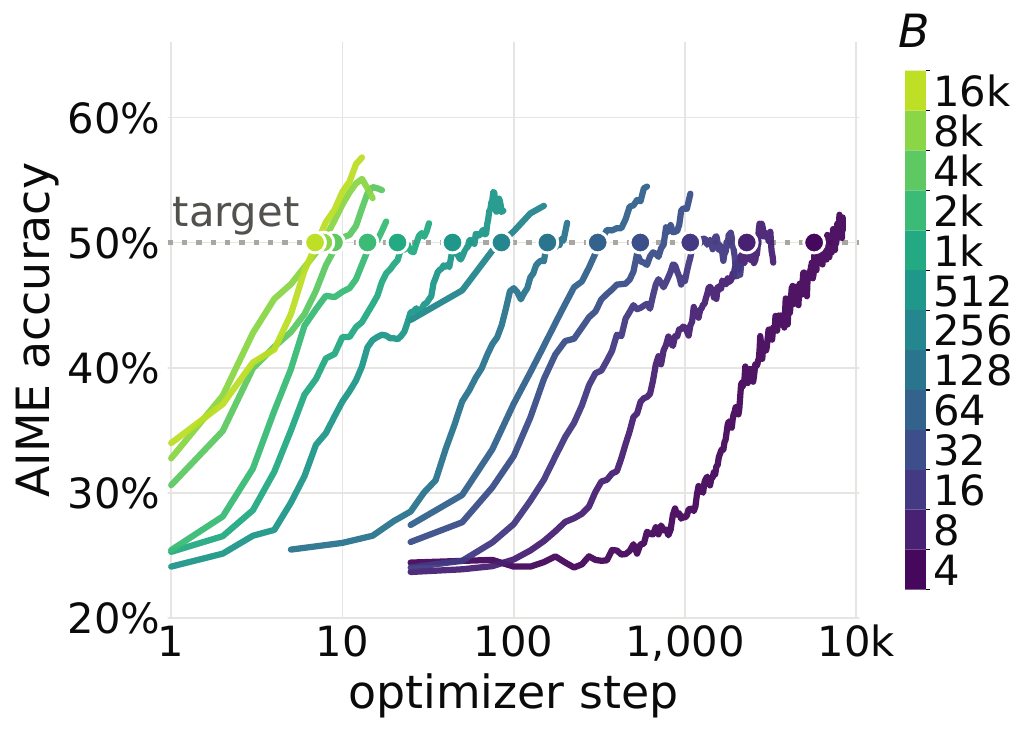}
        \caption{Scaling prompts at $K=16$ rollouts per prompt: best run at each number of prompts $B$.}
        \label{fig:traj-prompts}
    \end{minipage}\hfill
    \begin{minipage}[t]{0.485\linewidth}
        \centering
        \includegraphics[width=\linewidth]{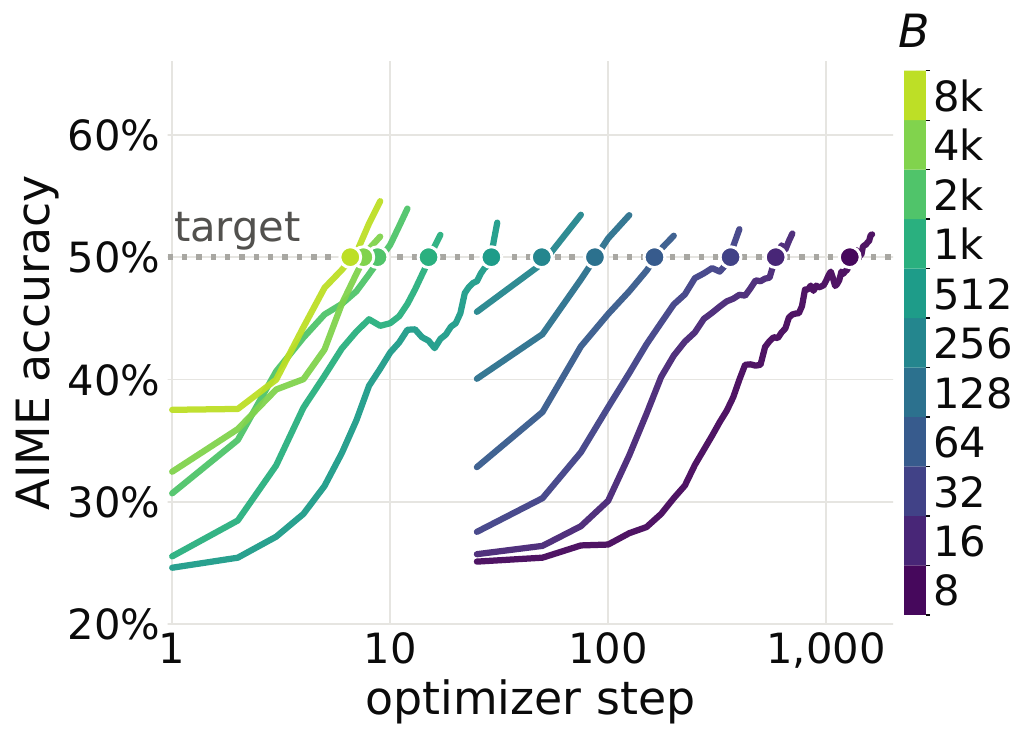}
        \caption{Scaling prompts at $K=64$ rollouts per prompt: best run at each number of prompts $B$.
        }
        \label{fig:traj-prompts64}
    \end{minipage}
\end{figure}

\begin{figure}[ht]
    \centering
    \begin{minipage}[t]{0.485\linewidth}
        \centering
        \includegraphics[width=\linewidth]{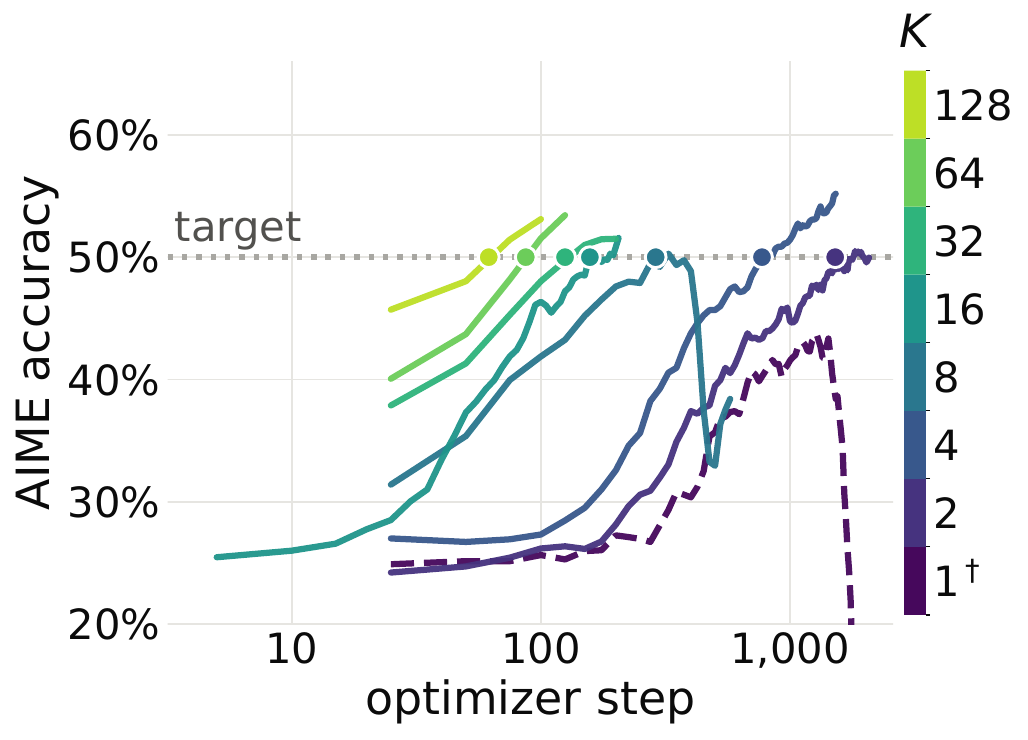}
        \caption{Scaling rollouts at $B=128$ prompts: best run at each number of rollouts per prompt $K$.}
        \label{fig:traj-rollouts}
    \end{minipage}\hfill
    \begin{minipage}[t]{0.485\linewidth}
        \centering
        \includegraphics[width=\linewidth]{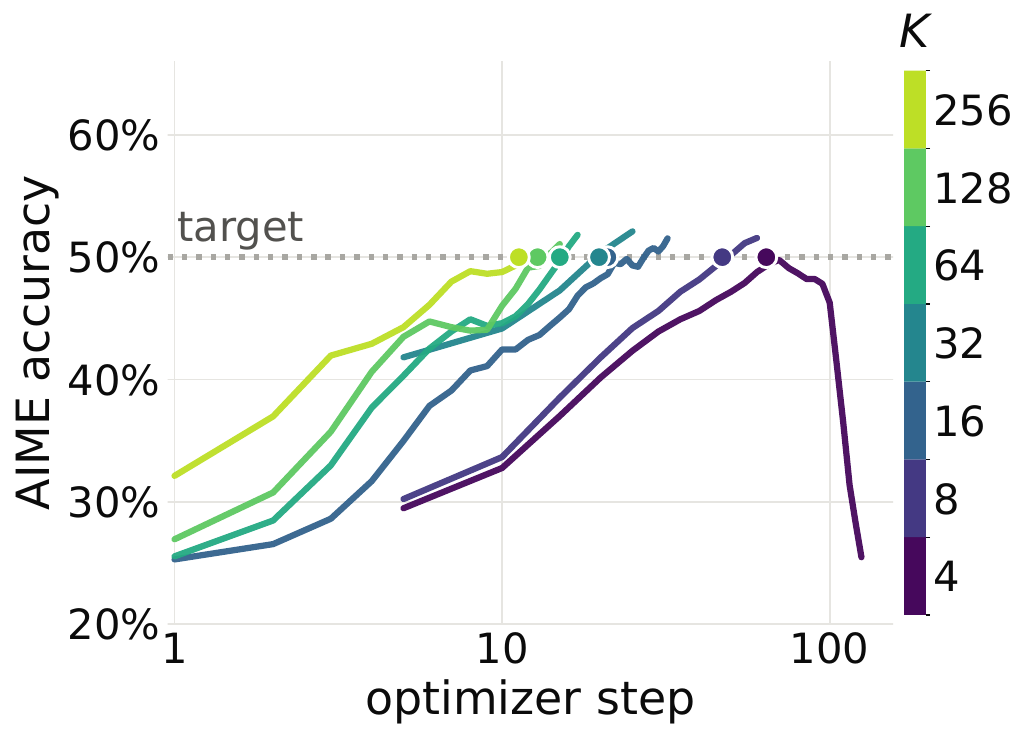}
        \caption{Scaling rollouts at $B=1024$ prompts: best run at each number of rollouts per prompt $K$.}
        \label{fig:traj-rollouts-b1024}
    \end{minipage}
\end{figure}

\begin{figure}[ht]
    \centering
    \includegraphics[width=\linewidth]{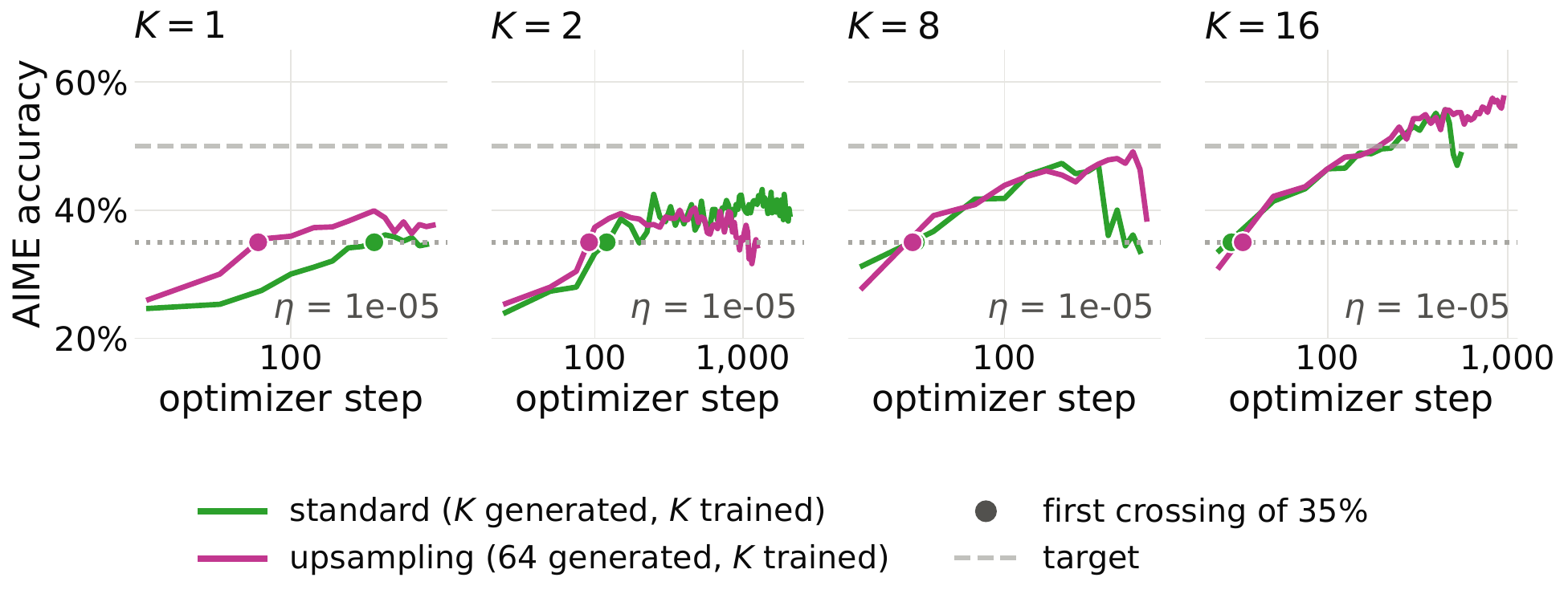}
    \caption{Upsampling versus standard GRPO at $B=128$, one run per method at each number of trained rollouts $K$. Upsampling (\textcolor{figmagenta}{magenta}) generates 64 rollouts per prompt for the advantage estimate and trains on $K$; standard GRPO (\textcolor{figgreen}{green}) generates and trains on the same $K$. Both methods are restricted to the learning rates run for both at that $K$, and the run shown is the one that rises fastest, i.e.\ first reaches 35\% (dots), so that a run is shown even where neither method reaches 50\% (dashed line). All runs shown use $\eta = 10^{-5}$; each trajectory is cut off once it collapses. With one or two rollouts the better advantage estimate gives a visibly faster rise; at $K \geq 8$ the two trajectories are indistinguishable.}
    \label{fig:traj-upsampling}
\end{figure}

Figures~\ref{fig:traj-prompts}--\ref{fig:traj-upsampling} show the validation trajectories behind the steps-to-target measurements in $\S$\ref{subsec:scale-prompts-rollouts} and $\S$\ref{subsec:upsampling}. Each curve is exactly the run plotted at that batch size in Figure~\ref{fig:sweeps} (or Figure~\ref{fig:upsampling}): KL coefficient $10^{-3}$, the learning rate that reaches the target in the fewest optimizer steps (shown in Figures~\ref{fig:lr-scaling} and~\ref{fig:upsampling}b), and the per-step-validated rerun where one exists. Colour encodes the batch size (colour bar); dots mark the interpolated first crossing of the target, which is the steps-to-target value used in the main figures. Curves are a 3-point moving average. When no run reaches the target, the run with the highest peak accuracy is shown as a dashed line, marked~$\dagger$ on the colour bar, for its full length.

\end{document}